\documentclass[9pt,twocolumn,twoside]{pnas-new}
\usepackage{pdfpages}

\articletype{}%%%% Article topic/classification

\templatetype{pnasresearcharticle} % Choose template
\setboolean{displaywatermark}{false}

\begin{document}

\title{Action as anchor: Constructing global structure through closed loops from the inside-out}

% Use letters for affiliations, numbers to show equal authorship (if applicable) and to indicate the corresponding author
\author[a]{Siyi Lyu}
\author[a,1]{Feng Yan}

\affil[a]{School of Electronic Science and Engineering, Nanjing University, China}

% Please give the surname of the lead author for the running footer
\leadauthor{Lyu}

% Please add a significance statement to explain the relevance of your work
\significancestatement{Living organisms cannot sense external reference frames directly: receiving only local sensations, how do they assemble these pieces into a harmonious whole? Prevailing models in cognitive science and artificial intelligence work from the outside in, presupposing external state variables and casting cognition as inverse estimation. Here we invert this logic by treating self-generated action as the structural anchor of cognition. Whenever sensory variation obeys the composition laws of movement, action itself organizes sensation. This action-anchored structure enables navigation across untraveled routes, aligns internal modules, adapts rapidly to bodily changes and tools, and distills interaction symmetries into compact abstractions, offering a constructive mechanism for biological coding and adaptive machines.}

% Please include corresponding author, author contribution and author declaration information
\authorcontributions{S.L. and F.Y. conceived the core ideas; S.L. developed the mathematical theory and algorithmic network; S.L. and F.Y. wrote the paper.}
\authordeclaration{The authors declare no competing interest.}
\correspondingauthor{\textsuperscript{1}To whom correspondence should be addressed. E-mail: fyan@nju.edu.cn}

% At least three keywords are required at submission. Please provide three to five keywords, separated by the pipe symbol.
\keywords{embodied cognition $|$ sensorimotor loops $|$ multisensory integration $|$ interaction symmetry}

\begin{abstract}
Without an external reference frame, an individual receives only local sensations and its own movements, yet has to form a consistent account of the world while bringing internal modules into agreement. Rather than inferring preset external variables from sensory features, we propose an inside-out paradigm that anchors sensation onto self-generated action. When sensory change conforms to the composition law of action, action can explain sensation, and meeting this condition rests on loop matching: a recurring sensation forms a sensory loop; if the accumulated actions also return to their origin, the sensory and action loops correspond one-to-one to form a unified explanation, whereas if the sensation recurs before the actions return, this discrepancy indicates symmetries in body--environment interaction. Formalizing this principle yields an action-group code in which any starting point serves equally well as reference, a local energy that measures disagreement across transitions, and online relaxation dynamics that bring neighboring estimates into mutual agreement while automatically merging states indistinguishable under interaction. Compared experimentally with outside-in world models, action anchoring composes untraveled routes and aligns modules through group structure, adapts rapidly by re-anchoring new sensations onto unchanged action laws, and represents objects through interaction symmetries to prune futile moves in search.
\end{abstract}

\dates{This manuscript was compiled on \today}
\doi{}

\maketitle

\fancyhf{}
\renewcommand{\headrulewidth}{0pt}
\renewcommand{\footrulewidth}{0pt}
\fancyfoot[C]{\footerfont\thepage}

\fancypagestyle{firststyle}{
  \fancyhf{}
  \renewcommand{\headrulewidth}{0pt}
  \renewcommand{\footrulewidth}{0pt}
  \fancyfoot[C]{\footerfont\thepage}
}
\thispagestyle{firststyle}

\ifthenelse{\boolean{shortarticle}}{\ifthenelse{\boolean{singlecolumn}}{\abscontentformatted}{\abscontent}}{}

\Firstpage

%The \Firstpage command is used to format the first page text column size. The same size will be maintained for subsequent paragraph until the \Endparasplit or \Parasplit command is encountered.

Confronting an unknown world without external reference frames, living systems have access only to their own movements and sensory feedback. In this everyday biological setting, how does an individual receiving local sensations construct a globally consistent explanation of the world while aligning the inferences of its distinct internal modules?

Prevailing outside-in frameworks, from Bayesian perception to latent world models \cite{knill2004,hansen2024,assran2025}, assume that local sensations are generated by external low-dimensional latent variables \cite{tenenbaum2000,bengio2013,fefferman2016} and cast cognition as the inverse problem of inferring those preset states. Yet inverse inference is ill-posed \cite{poggio1985}, entailing ambiguity, steep computational costs \cite{bellman1961,tsotsos1990,fefferman2016}, brittle generalization when conditions shift \cite{scholkopf2021}, and an epistemic infinite regress \cite{ryle1949,harnad1990,bickhard2009}. Rather than presupposing external latent variables, an inside-out perspective rethinks the problem: the low-dimensional, compositional, and adaptive traits of biological representations may arise from anchoring sensory changes onto the organism's own actions.

Across disciplines, inquiries into cognition without built-in priors have repeatedly pointed to action. Poincar\'e argued that deriving spatial cognition from local sensations rests on voluntary actions that compensate for sensory changes \cite{poincare1905}. Merleau-Ponty and Gibson grounded perception in motor intentionality rather than inverse inference \cite{merleauponty2012,gibson1979}. Sensorimotor contingency theory explained cognition through action--sensation dependencies \cite{oregan2001,philipona2003,laflaquiere2015,terekhov2016}, while geometric and neuroscientific accounts emphasized intrinsic geometry and endogenous motor initiative in brain computation \cite{pellionisz1980,koenderink1990,llinas2001,buzsaki2019}. Yet a systematic theory and dynamical process specifying how this occurs remain lacking.
\Endparasplit

Intuitively, following Poincar\'e's principle of motor compensation \cite{poincare1905}, anchoring sensation onto internal motor structure hinges on forming closed loops: perceptual recurrence closes a sensory loop in the world, while accumulated movements composing to the identity close an action loop in the body. Only when both loops close together do internal action chains match external sensory states one-to-one, locking into a unique code up to choice of origin; conversely, sensory closure without action closure reveals a symmetry in body--environment interaction.

Formalizing this loop mechanism via sheaf and torsor theory \cite{ghrist2025} yields an equivariant code in irreducible orthogonal blocks of the action group, a local energy $\mathcal{E}$ whose descent brings transitions and modules into mutual agreement, and a gauge-invariant loop mismatch $F$ measuring residual discrepancy. Two comparisons against outside-in latent world models (V-JEPA~2 and TD-MPC2) demonstrate what this paradigm achieves. First, in an eye--hand coordination task across tool use and altered motor degrees of freedom, anchoring in action builds a cognitive-map-like structure that solves $97.1\%$ of untraveled routes, aligns vision and touch naturally, and adapts up to $600\times$ faster than V-JEPA~2 and $280\times$ faster than TD-MPC2 after unannounced bodily changes while achieving higher accuracy. Second, in combinatorial search for unseen multi-object targets, encoding objects through their interaction symmetries eliminates futile moves such as rotating a sphere to alter its appearance, shrinking the search space by $1{,}152\times$ and reaching all four-object targets in $141$ mean steps ($100\%$ success) versus $393$ steps ($83\%$) for V-JEPA~2 and $862$ steps ($15\%$) for TD-MPC2.

\section*{Theory: Closing sensory and action loops forms a unique code and captures symmetry}

\begin{figure*}[b!]
\centering
\includegraphics[width=\textwidth]{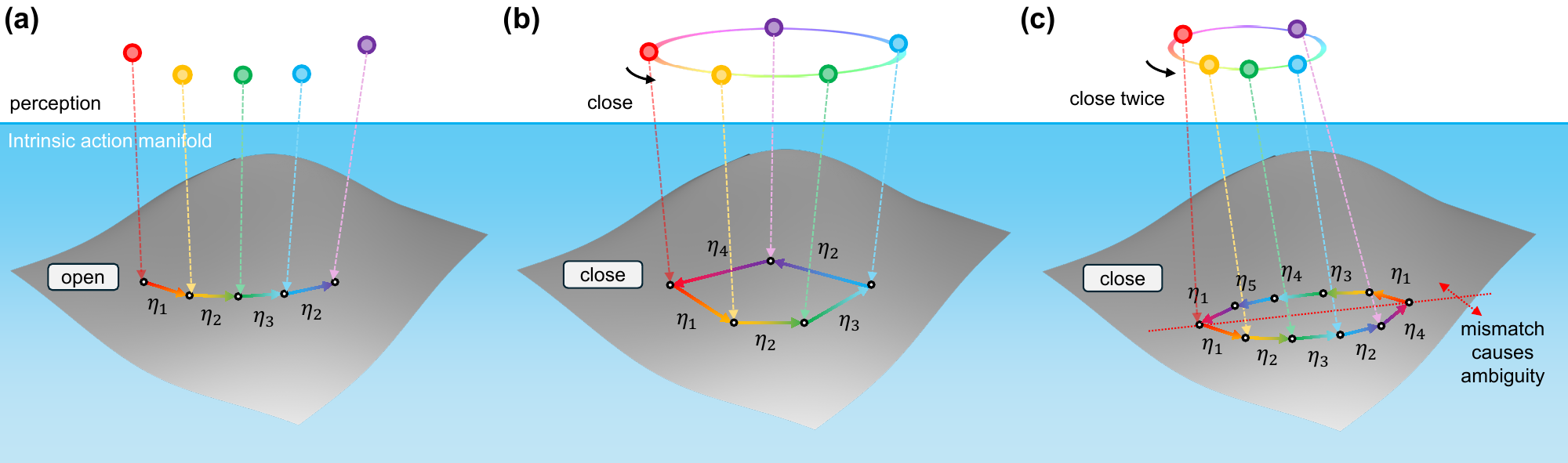}
\caption{\textbf{Inside-out encoding by anchoring external percepts onto an internal action manifold.} Colored nodes (red to violet) denote an unlabeled series of external percepts; the underlying action manifold represents internal body-posture configurations. \textbf{(a) Naive coding.} Actions link percepts along an open path, equivalent to a lookup-table code whose uncertainty stems from the initial node's estimate. \textbf{(b) Both close.} When a recurring percept closes a sensory loop just as body posture returns to its origin, a one-to-one encoding is established. \textbf{(c) Percepts close ahead of action.} When the sensory loop closes ahead of body posture, mismatch causes ambiguity: the percept returns to red twice within one action loop (twofold symmetry), so a single percept corresponds to two internal posture estimates.}
\label{fig:fig1}
\end{figure*}

Facing an unknown world, an individual receives a stream of local percepts $V = \{v_i\}_{i=1}^k$, such as the sequence of views experienced while turning the head horizontally, alongside information about its own actions. Modeling these actions as a group $G$, without external reference frames, the individual relies on them to calibrate the percepts by assigning each $v_i$ an estimate $g_{v_i} \in G$.

If the $k$ percepts are unlinked, each $g_{v_i}$ is chosen independently from $G$, leaving $|G|^k$ arbitrary assignments with no explanatory power. To constrain these percepts relative to itself, the individual generates them through movement, linking transitions into a directed sensorimotor graph $X = (V, E)$ in which each edge $e = (u, v, \eta_e) \in E$ records an action $\eta_e \in G$ taking percept $u \in V$ to percept $v \in V$.
Without loop closure, linking $k$ percepts along an open chain $v_1 \xrightarrow{\eta_1} v_2 \cdots \xrightarrow{\eta_{k-1}} v_k$ yields a naive lookup-table code (Fig.~\ref{fig:fig1}a): picking any starting estimate $g_{v_1} \in G$ fixes all subsequent estimates via $g_{v_m} = g_{v_1}\eta_1 \cdots \eta_{m-1}$, reducing $|G|^k$ possibilities to $|G|$ choices of origin. Yet this lookup-table code records only the action history taken so far: because every estimate is dictated solely by the motor sequence, the code is identical across environments with different geometries or symmetries, and cannot predict whether an untraveled sequence of actions will reach a known percept.

The world constrains the code only when a percept recurs at $v$, closing a sensory loop $\gamma$ over actions $\eta_1, \dots, \eta_L$ with accumulated loop action $h_\gamma = \eta_1 \cdots \eta_L \in G$. Returning to the same percept demands $g_v h_\gamma = g_v$. When actions also close ($h_\gamma = 1_G$) around every sensory loop, this condition holds everywhere (Fig.~\ref{fig:fig1}b): all estimates agree and match external sensory states one-to-one up to $g_{v_1}$. Conversely, when a percept recurs without actions closing ($h_\gamma \neq 1_G$), $g_v h_\gamma = g_v$ prevents a single-valued assignment in $G$ (Fig.~\ref{fig:fig1}c). Instead, the accumulated actions across loops at $v$ generate a subgroup $H \le G$ specifying the interaction symmetry: during a $360^\circ$ horizontal turn in a twofold-symmetric room, views repeat at both $180^\circ$ and $360^\circ$, yielding $H = \{1_G, r_{180^\circ}\}$ and halving the distinguishable states to $|G|/|H|$.

When an individual has $j$ internal modules, modeling their actions as a product group $G = G_1 \times \dots \times G_j$ extends motor compensation to displacements across modules. Without presupposing prior sensory modalities, each percept $v \in V$ enters as a whole; for two modules ($G = G_1 \times G_2$), this places single-module moves $(\eta_1, 1_{G_2})$, $(1_{G_1}, \eta_2)$ and coupled moves $(\eta_1, \eta_2)$ on the same graph $X$. When loops close with $h_\gamma = (1_{G_1}, 1_{G_2}) = 1_G$, percepts lock one-to-one onto joint estimates $g_v = (g_{v,1}, g_{v,2})$ up to origin, even when $G_1$ and $G_2$ have distinct kinematics---such as an eye rotating faster and about different axes than a hand. For any transition $g_u^{-1}g_w = (\delta_1, \delta_2)$ from $u$ to $w$, if module~2 moves by $(1_{G_1}, \delta_2)$ to $v$, $g_v^{-1}g_w = (\delta_1, 1_{G_2})$ gives module~1's compensating move to reach $w$, and conversely $(1_{G_1}, \delta_2)$ compensates after $(\delta_1, 1_{G_2})$. Closing loops on a single percept graph thus builds a world code and self-aligns internal modules at once.

\subsection*{Assumptions}

Formalizing this loop process requires setting its scope and four assumptions. Because bodily movements such as cyclic limb steps and rotations operate over bounded, closed ranges, $G$ is restricted to finite or compact groups. Expressing estimates and actions in a computable form then assumes: (i) \emph{faithfulness}, so this form preserves the group structure of $G$; (ii) \emph{isometric equivariance}, meaning an action updates estimates through an operator determined solely by that action while preserving geometric relationships (inner products) between estimates without gain or distortion; (iii) \emph{no absolute frame}, so choosing any starting estimate $g_{v_1}$ leaves transition compatibility across the graph unchanged; and (iv) \emph{transition agreement}, meaning estimates across $e = (u, v, \eta_e)$ agree when the estimate at $u$ transformed by the action equals the estimate at $v$. Together, these four assumptions determine the concrete representation of estimates and actions, the energy $\mathcal{E}$, loop mismatch $F$, and the online dynamics presented next.

\subsection*{Representation of estimates and actions}

To compute with estimates and actions, we seek a representation of $G$ satisfying assumptions (i)--(iv). For any finite or compact group $G$, the Peter--Weyl theorem \cite{peterweyl1927} provides a complete set of elementary building blocks---its inequivalent irreducible representations, analogous to independent Fourier frequency channels $\mu$ that capture variations across $G$ at different scales. Expressing these blocks in real orthogonal form $\pi_\mu : G \to O(n_\mu)$ to meet (i)--(iv), we represent each selected channel $\mu \in \hat{\Lambda}$ by an $n_\mu \times n_\mu$ matrix block:
\begin{align*}
M_v = \bigoplus_{\mu \in \hat{\Lambda}} M_v(\mu), \qquad
\Pi(\eta) = \bigoplus_{\mu \in \hat{\Lambda}} \pi_\mu(\eta). \numberthis \label{eqn:code}
\end{align*}
Here $\bigoplus$ stacks all selected channels into one joint code. $\Pi(\eta)$ represents action $\eta \in G$ as a group operator whose orthogonal blocks $\pi_\mu(\eta) \in O(n_\mu)$ compose movements and map $1_G$ to $I$. $M_v$ encodes the estimate at percept $v \in V$ with blocks $M_v(\mu) \in \mathbb{R}^{n_\mu \times n_\mu}$: assigning an estimate $g_v$ uses the same mapping $M_v(\mu) = \pi_\mu(g_v)$, yet $M_v$ is merely a vertex assignment, with no group structure or fixed identity element of its own. For $j$ internal modules ($G = G_1 \times \dots \times G_j$), each joint channel $\mu = (\mu_1, \dots, \mu_j)$ is built from the tensor product of the modules' representations. Applying Eq.~\ref{eqn:code} requires selecting active channels $\hat{\Lambda}$ to preserve faithfulness ($\bigcap_{\mu \in \hat{\Lambda}} \ker \pi_\mu = \{1_G\}$, so no non-identity action acts trivially across all channels), with each channel assigned a weight $w_\mu > 0$.

\subsection*{Consistency energy and loop mismatch}

With estimates and actions expressed as above on $X = (V, E)$, assumption~(iv) states that an edge $e = (u, v, \eta_e)$ agrees when $M_u \Pi(\eta_e) = M_v$, leading to the consistency energy
\begin{align*}
\mathcal{E}(X) &= \frac{1}{|E|} \sum_{e=(u,v,\eta_e)\in E} \operatorname{tr}\!\Big(W\big[I - (M_u\Pi(\eta_e))^{\top} M_v\big]\Big) \\
     &= \frac{1}{|E|} \sum_{e=(u,v,\eta_e)\in E} \sum_{\mu \in \hat{\Lambda}} w_\mu \\
     &\quad \times \Big( n_\mu - \operatorname{tr}\!\big[\pi_\mu(\eta_e)^{\top} M_u(\mu)^{\top} M_v(\mu)\big] \Big). \numberthis \label{eqn:energy}
\end{align*}
This energy has a structure similar to those in Hopfield networks \cite{hopfield1982} and lattice gauge glasses \cite{kogut1979}. Here $|E|$ counts all experienced transitions, $I = \bigoplus_{\mu \in \hat{\Lambda}} I_{n_\mu}$ stacks the $n_\mu \times n_\mu$ identity matrices $I_{n_\mu}$, $W = \bigoplus_{\mu \in \hat{\Lambda}} w_\mu I_{n_\mu}$ collects the channel weights $w_\mu > 0$, and $\operatorname{tr}[\pi_\mu(\eta_e)^{\top} M_u(\mu)^{\top} M_v(\mu)]$ is the matrix inner product between $M_u(\mu)\pi_\mu(\eta_e)$ and $M_v(\mu)$.

Physically, descending $\mathcal{E}(X)$ drives local estimates across the graph toward maximal mutual agreement: orthogonal blocks reach their maximum inner product $\operatorname{tr}(I_{n_\mu}) = n_\mu$ (and the minimum $\mathcal{E}(X) = 0$) if and only if $M_u(\mu)\pi_\mu(\eta_e) = M_v(\mu)$ on every edge. Without perceptual recurrence, setting $M_v = M_u\Pi(\eta_e)$ achieves $\mathcal{E}(X) = 0$ automatically. When a recurring percept closes a loop $\gamma$ with composed action $\Pi(h_\gamma) = \Pi(\eta_1)\cdots\Pi(\eta_L)$, matching every edge around $\gamma$ requires $M_v\Pi(h_\gamma) = M_v$: if actions cancel to the identity ($\Pi(h_\gamma) = I$), all edges match and $\mathcal{E}(X) = 0$; if $\Pi(h_\gamma) \neq I$, orthogonal blocks cannot match everywhere around the loop, keeping inner products below $n_\mu$ and $\mathcal{E}(X) > 0$. Finally, $\mathcal{E}(X)$ is purely local across edges and invariant to any global shift $M_v \mapsto \Pi(k)M_v$ ($k \in G$), as $\Pi(k)^{\top}\Pi(k) = I$ cancels $k$ in $M_u^{\top}M_v$.

Around closed sensory loops at $v$ whose accumulated actions generate a subgroup $H \le G$, residual discrepancy is captured by the loop mismatch
\begin{align*}
F = \operatorname{tr}\!\big[W(I - \overline{\Pi}_H)\big] = \sum_{\mu \in \hat{\Lambda}} w_\mu (n_\mu - f_\mu), \numberthis \label{eqn:frustration}
\end{align*}
where $\overline{\Pi}_H = \frac{1}{|H|}\sum_{h \in H} \Pi(h)$ and $f_\mu = \frac{1}{|H|}\sum_{h \in H}\operatorname{tr}\pi_\mu(h)$ (replaced by the Haar average when $H$ is continuous). 

Because an orthogonal block $M_v(\mu)$ and its loop prediction $M_v(\mu)\pi_\mu(h)$ have inner product $\operatorname{tr}\pi_\mu(h)$, $f_\mu$ measures their average inner product over $H$, giving $F = 0$ when $H = \{1_G\}$ and $F > 0$ otherwise. As all $h \in H$ return to the same percept $v$, lowering $\mathcal{E}(X)$ merges the $|H|$ orthogonal predictions $\{M_v\Pi(h)\}_{h \in H}$ at $v$ into their average $M_v\overline{\Pi}_H$. Since applying any $h' \in H$ merely reorders this sum so that $(M_v\overline{\Pi}_H)\Pi(h') = M_v\overline{\Pi}_H$, sets of $|H|$ indistinguishable estimates collapse together, encoding only the $|G|/|H|$ distinguishable states and dropping $\operatorname{rank} M_v(\mu)$ from $n_\mu$ to $f_\mu$. Like $\mathcal{E}(X)$, $F \ge 0$ depends only on internal loop actions and is invariant under any global shift $k \in G$.

\subsection*{Online dynamics}

As the individual moves, $X = (V, E)$ and its estimates update online. Because percepts arrive sequentially from outside, the individual checks only whether the current percept has been seen before: starting from $M_{v_1} = I$, taking action $\eta$ from $u$ to an unseen percept $v$ adds $v$ and edge $(u, v, \eta)$ with $M_v = M_u\Pi(\eta)$, whereas re-encountering a seen percept $v$ adds $(u, v, \eta)$ and closes a loop. At fixed intervals, vertices descend $\mathcal{E}(X)$ locally. For $v$ to agree with its neighbors, each incoming edge $(u, v, \eta)$ predicts $M_u\Pi(\eta)$ and each outgoing edge $(v, w, \eta)$ predicts $M_w\Pi(\eta)^{\top}$ (from $M_v\Pi(\eta) = M_w$). Pooling these neighbor predictions with $v$'s current estimate and normalizing yields the parallel update
\begin{equation}
\begin{aligned}
S_v &= d_v M_v + \sum_{(u,v,\eta)\in E} M_u \Pi(\eta) + \sum_{(v,w,\eta)\in E} M_w \Pi(\eta)^{\top}, \\
M_v &\leftarrow (\sqrt{D}/\|S_v\|_F)\, S_v.
\end{aligned}
\label{eqn:dynamics}
\end{equation}
Here $d_v$ counts incoming and outgoing transitions at $v$, $D = \sum_{\mu \in \hat{\Lambda}} n_\mu$ is the squared norm of an orthogonal code, and $\|S_v\|_F$ is the Frobenius norm across all channels. Retaining $d_v M_v$ matches the weight of the $d_v$ neighbor predictions, providing inertia against oscillation during synchronous updates. Normalizing the whole code by $\|S_v\|_F$ prevents amplitude decay while accommodating both loop cases: when $F = 0$, consistent predictions preserve orthogonal blocks; when $F > 0$, conflicting predictions cancel within $S_v$ so blocks drop naturally to rank $f_\mu$.

How assumptions (i)--(iv) yield the representation in Eq.~\ref{eqn:code}, the sheaf-theoretic formalization of these quantities, and the convergence of Eq.~\ref{eqn:dynamics} are detailed in \emph{SI Appendix}.

\section*{Action-anchored coding builds structure, aligns modules, and adapts rapidly to changes}

\begin{figure*}[t!]
\centering
\includegraphics[width=\textwidth]{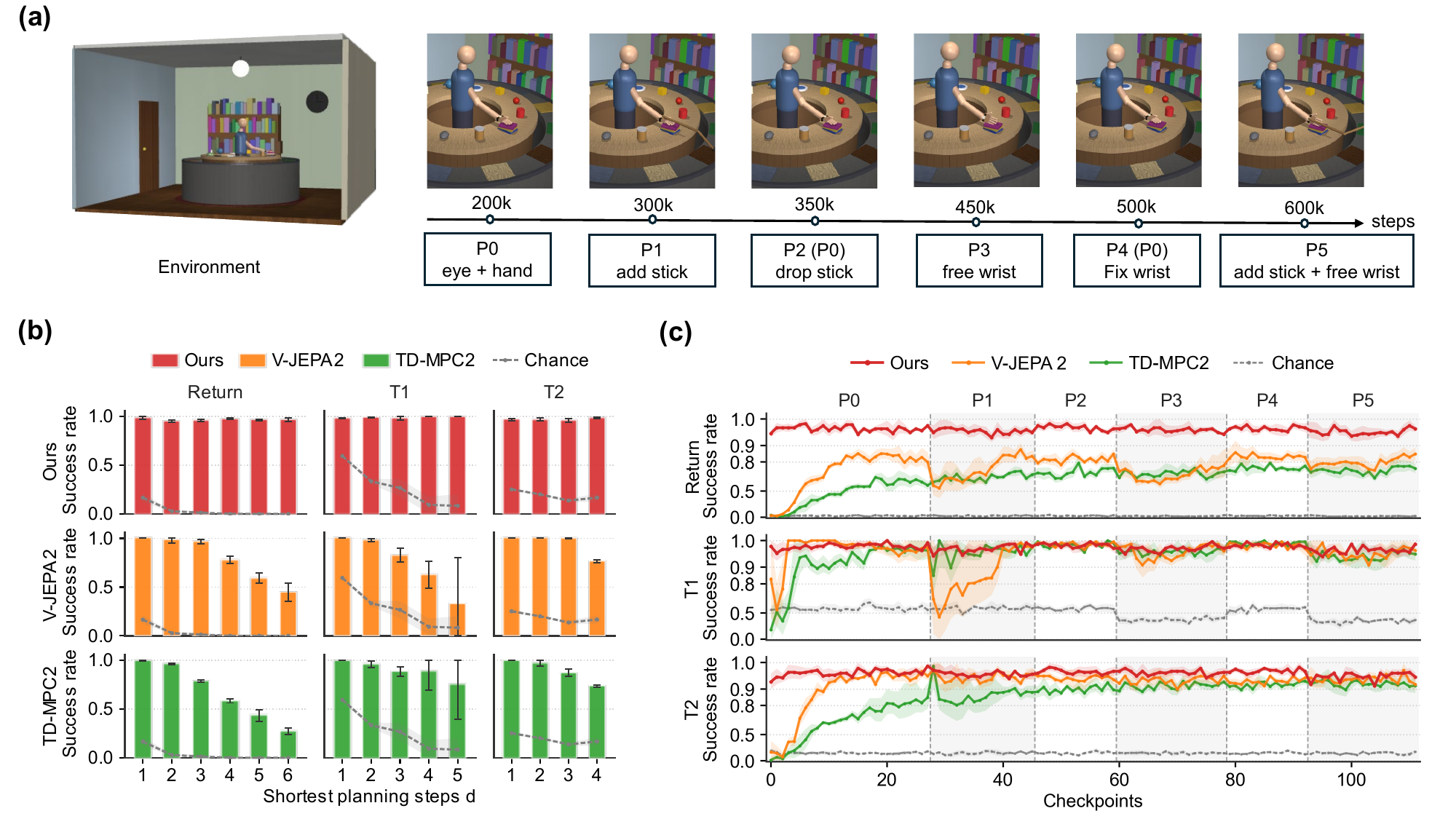}
\caption{\textbf{Action-anchored structure enables multi-step planning, cross-module alignment, and rapid adaptation across changes.} \textbf{(a) Experimental setup.} Simulated MuJoCo room environment and the six-phase continual stream (\textsf{P0}--\textsf{P5}). \textbf{(b) Success by start-to-goal distance.} Task success rate as a function of the shortest planning steps $d$. \textbf{(c) Learning trajectory.} Task success rates across all evaluation checkpoints spanning \textsf{P0}--\textsf{P5} (vertical dashed lines and alternating shading mark phase transitions). Data in \textbf{(b)} and \textbf{(c)} show the mean across three random seeds; error bars and shaded bands denote $\pm 1$ standard deviation.}
\label{fig:fig2}
\end{figure*}

An exploratory sensorimotor experiment examines the general regime in which sensory feedback is rich enough that distinct configurations evoke distinct sensations ($F = 0$). A simulated agent (Fig.~\ref{fig:fig2}a) acts through the product group $G = \mathrm{SO}(3) \times C_{12} \times C_6$, combining three-dimensional eye rotations, circular arm steps, and wrist rolls. At each step of a random walk, the agent receives only a percept (vision and touch as a whole) and its own movement. Action-anchored coding, which tests percepts only for recurrence, is compared on the same stream against two latent world models, V-JEPA~2 \cite{assran2025} and TD-MPC2 \cite{hansen2024}.

To test adaptation to morphological change, we alter the body through tools and a new motor module without notice across six phases: bare hand with a fixed wrist (\textsf{P0}), holding a stick to reach an outer ledge (\textsf{P1}), dropping the stick (\textsf{P2}), freeing the wrist-roll module (\textsf{P3}), fixing the wrist again (\textsf{P4}), and combining the stick with the wrist module (\textsf{P5}). Throughout the process, internal structure is probed at $112$ checkpoints across $600{,}000$ steps on three tasks, each pairing two experienced states as start and goal: \textbf{Return} coordinates all active modules to restore the goal configuration; \textbf{T1} fixes the eye and drives the limb modules to bring the effector into gaze; and \textbf{T2} fixes the limb and drives the eye module to center gaze on the effector. Thus, success on Return measures global structure, whereas success on T1 and T2 probes inter-module alignment.

For planning, action-anchored coding bridges the discrepancy between current percept $u$ and goal percept $v^*$ (with codes $M_u$ and $M_{v^*}$) by descending consistency energy toward the target. Specifically, candidate movement words $\omega$ within the remaining step budget are scored through their composite representation $\Pi(\omega)$ via
\begin{equation}
\mathcal{E}(\omega) = \operatorname{tr}\!\Big[ W \big(I - \Pi(\omega)^{\top} M_u^{\top} M_{v^*}\big) \Big],
\label{eq:plan_exp1}
\end{equation}
and the shortest minimizing word is executed step by step in closed loop. By contrast, V-JEPA~2 and TD-MPC2 plan in closed loop over three-step latent rollouts using their native trajectory optimizers.

\subsection*{Intrinsic geometry organizes percepts into a navigable map}
As percepts recur along the walk, the experience graph closes over $1.6\times 10^4$ loops by the end of \textsf{P5}, locking local sensations onto the group structure so that relations between states are determined by internal algebra rather than by recorded paths.

First, this global relational closure endows the graph with cognitive-map-like structure \cite{tolman1948} across unvisited routes: although $52.9\%$ of evaluation trials have no recorded path in prior experience, action-anchored coding solves $97.1\%$ of these unseen routes and actively traverses never-experienced transitions in $60.9\%$ of trials.

Second, energy descent follows geodesics of the motor manifold. On Return, when the shortest path between start and goal is $d$ moves, completion within $d$ moves reaches $96.1\%$ for action-anchored coding, versus $61.3\%$ for V-JEPA~2 and $69.8\%$ for TD-MPC2. As the step budget is relaxed, accuracy across all tasks plateaus at $d + 2$ moves---reaching $96.7\%$, $82.6\%$, and $71.1\%$ on Return, respectively---capturing each model's planning ceiling. Completion within $d + 2$ moves therefore defines \emph{success rate} hereafter.

Third, this algebraic structure sustains long-horizon planning (Fig.~\ref{fig:fig2}b). As the minimal planning steps $d$ increase from $1$ to $6$, action-anchored coding remains nearly unchanged, whereas both world models decline steadily, consistent with multi-step rollout drift in latent world models \cite{Thrush2022,lyu2026}.

\subsection*{Sensorimotor loop closures align motor modules}
Inter-module alignment is not merely a mechanical relation among body modules; rather, it reflects how distinct modules co-express the same external physical quantity through sensory feedback, and is therefore defined by sensorimotor loops. Closing nearly $1.2\times 10^4$ mixed eye--limb loops across \textsf{P0}--\textsf{P5}, action-anchored coding sustains phase-mean success rates of $95.5\%\text{--}98.7\%$ across all phases on both T1 and T2 (Fig.~\ref{fig:fig2}c), maintaining alignment seamlessly as external conditions shift. World models reach comparable accuracy at the end of each phase ($85.3\%\text{--}99.7\%$), yet suffer abrupt drops at phase boundaries where external geometry redefines alignment---most starkly when grasping the stick in early \textsf{P1} drives V-JEPA~2 on T1 down to $44.3\%$, below random-action chance ($56.2\%$). Defining alignment structurally through loop closures rather than fitting goal mappings thus prevents boundary collapse.

\subsection*{Re-anchoring enables fast adaptation}
Grasping a tool or adding a wrist module alters the body--world interaction state---reshaping sensorimotor loops without overturning either the external world or intrinsic action laws---so adaptation requires only re-anchoring new percepts onto $G$ rather than refitting an entire predictive structure. Measured by the steps required to return to steady-state accuracy (Fig.~\ref{fig:fig2}c), action-anchored coding stabilizes across the three novel interaction phases (\textsf{P1}, \textsf{P3}, and \textsf{P5}) in an average of $83$ steps per transition. Relative to V-JEPA~2 and TD-MPC2, recovery is $600\times$ and $280\times$ faster on Return, $360\times$ and $4\times$ faster on T1, and matches V-JEPA~2 while reaching steady state $80\times$ faster than TD-MPC2 on T2, achieving higher mean accuracy across those phases on all three tasks. By contrast, when the stick is dropped (\textsf{P2}) or the wrist fixed again (\textsf{P4}), all three methods return rapidly to steady state, showing that all retain prior memory and structure while differing sharply when new interaction states have to be absorbed.

\section*{Interaction symmetries induce learned abstractions that compress compositional search}

\begin{figure*}[t!]
\centering
\includegraphics[width=\textwidth]{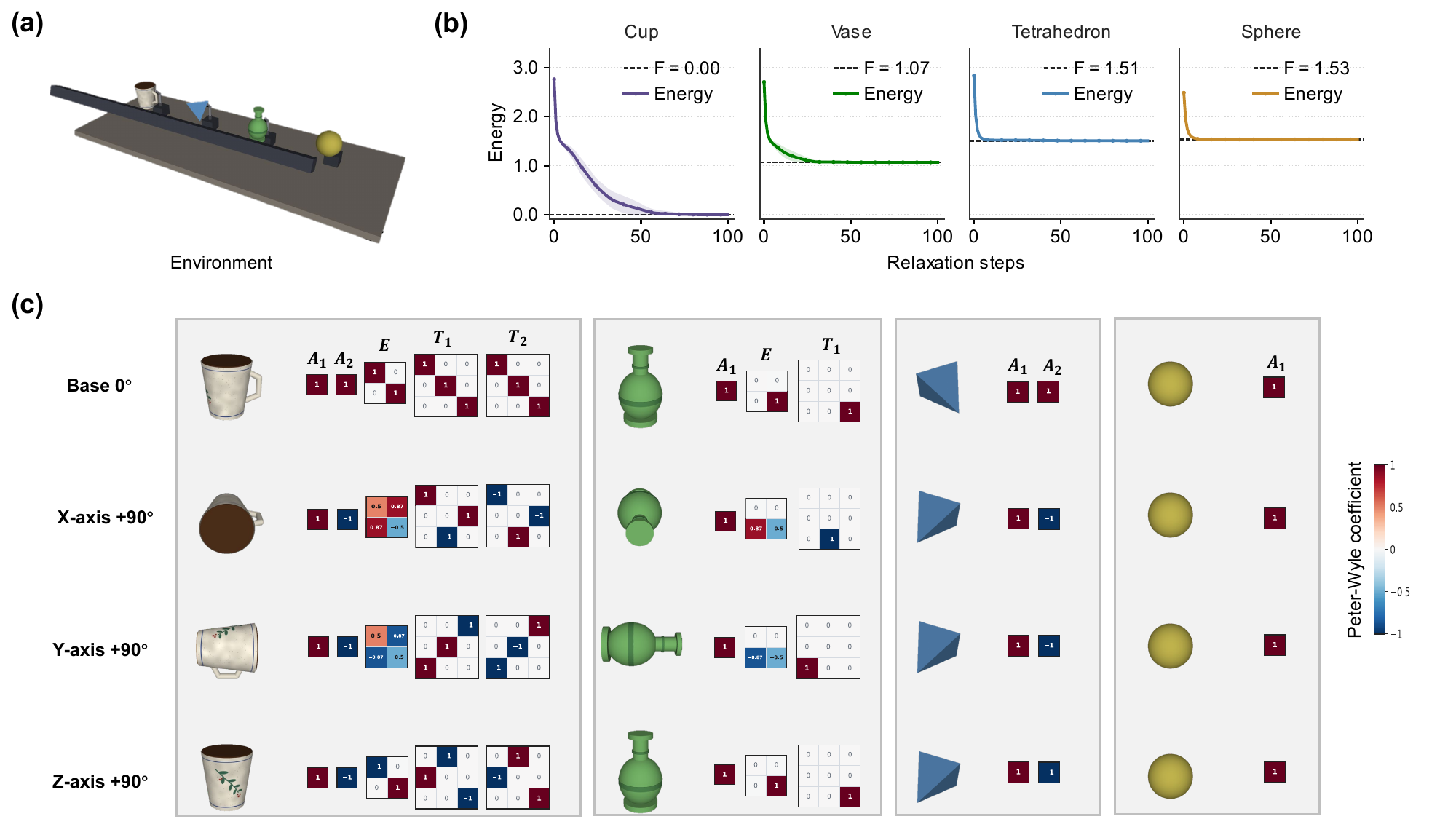}
\caption{\textbf{Interaction symmetry captured as a learned object abstraction.} \textbf{(a) Experimental environment.} An agent controls motorized mounts to rotate four objects: a cup (asymmetric), a vase (axially symmetric), a tetrahedron (tetrahedrally symmetric), and a sphere (fully symmetric). \textbf{(b) Consistency energy per object.} Relaxation of consistency energy $\mathcal{E}$ over steps and the final loop-mismatch values ($F = 0.00, 1.07, 1.51,$ and $1.53$, horizontal dashed lines; mean and $\pm 1$ standard deviation across three random seeds). \textbf{(c) Peter--Weyl codes capture interaction symmetry.} Representation-channel encodings of the four objects at the base orientation and after $90^\circ$ rotations about the $x$-, $y$-, and $z$-axes.}
\label{fig:fig3}
\end{figure*}

A second experiment examines the regime in which distinct movements yield identical sensations ($F > 0$), testing how interaction symmetries are abstracted and exploited in combinatorial search. Comparing the same three models as above on a sensorimotor stream, the agent acts through $G = O^4$ by applying $\pm 90^\circ$ quarter-turns about the $x$-, $y$-, and $z$-axes across four motorized mounts ($|O| = 24$ each). The mounts hold four objects with distinct symmetries (Fig.~\ref{fig:fig3}a): an asymmetric painted cup, a vase, a tetrahedron, and a sphere, whose joint appearance forms a single percept. Starting from a shared front-facing base pose, training manipulates only one object at a time, exposing the agent solely to single-object perceptual changes. After learning, the agent has to draw on this independent single-object knowledge to plan movements that reach unseen percepts with $k \in \{2, 3, 4\}$ objects displaced simultaneously within $1{,}000$ steps.

Methodologically, action-anchored coding does not take the target percept as a planning input; after minimizing consistency energy $\mathcal{E}$, it uses the learned representation to search distinct action combinations from shortest to longest step count until reaching the target percept. By contrast, V-JEPA~2 and TD-MPC2 take the target percept and first plan with their native latent planners (\emph{plan-only}); if native planning stalls before reaching the goal, they switch to a similar search strategy over their own learned latent space that actively avoids previously visited states (\emph{plan+explore}).

\subsection*{Interaction symmetries form object-specific abstract codes and shrink the state space}
Within this framework, object representation derives from interaction properties defined by sensorimotor loops rather than from visual similarity. When an object possesses symmetry, distinct movements yield the same percept, causing the perceptual loop in the world to close before the motor loop of the body closes.

The Peter--Weyl representation encodes these interaction symmetries, forming a distinct learned abstraction for each object. Under $G = O^4$, each $O$ governs a single mount's motor actions and decomposes into five irreducible blocks $(\mathrm{A}_1, \mathrm{A}_2, \mathrm{E}, \mathrm{T}_1, \mathrm{T}_2)$ of dimensions $(1, 1, 2, 3, 3)$ (encoding an invariant baseline, $90^\circ$-turn parity, unsigned axis alignment, directed 3D orientation, and parity-twisted 3D orientation), forming $5^4 = 625$ blocks with $24^4 = 331{,}776$ parameters. Because training manipulates only one object at a time, each $O$ subspace encodes that individual object's information. As the four objects differ in interaction, descending $\mathcal{E}$ drives their subspaces to distinct residuals $F$ matching theoretical predictions (Fig.~\ref{fig:fig3}b): $0.0000$ (cup), $1.0672$ (vase), $1.5063$ (tetrahedron), and $1.5337$ (sphere). Whenever a movement leaves a percept unchanged, minimizing $\mathcal{E}$ demands the same node code before and after the move, pulling any geometric channel altered by that move to zero while retaining only those that track percept-altering movements (Fig.~\ref{fig:fig3}c). Consequently, the asymmetric cup retains full block ranks $(1, 1, 2, 3, 3)$ ($24$ states); the vase cancels $90^\circ$-roll channels to $(1, 0, 1, 1, 0)$, retaining only its directed symmetry axis ($6$ states); the tetrahedron lacks a single axis and contracts to $(1, 1, 0, 0, 0)$, tracking only $90^\circ$-turn parity between its two dual orientations ($2$ states); and the sphere contracts to $(1, 0, 0, 0, 0)$ ($1$ state). Combining these four learned abstractions shrinks the distinguishable state space from $331{,}776$ motor configurations to $24 \times 6 \times 2 \times 1 = 288$ equivalence classes, a $1{,}152\times$ compression.

\subsection*{Learned abstractions separate the unknowable from the unknown in combinatorial search}
Learning interaction symmetries improves combinatorial search by separating the \emph{unknowable} (pose differences erased by symmetry, such as rotating a sphere) from the genuinely \emph{unknown} (unvisited multi-object combinations) (Table~\ref{tab:exp2_search}). To isolate the contribution of this learned abstraction, a \emph{symmetry-blind} baseline applies the same shortest-to-longest action search directly over all $331{,}776$ motor configurations without symmetry reduction.

\setlength{\textfloatsep}{8pt}
\begin{table}[t]
\centering
\setlength{\belowcaptionskip}{2pt}
\setlength{\aboverulesep}{2pt}
\setlength{\belowrulesep}{2pt}
\caption{\textbf{Combinatorial search to unseen $k$-object targets.} Success rate for \emph{Plan-only} and success rate and mean steps for \emph{Full search}.}
\label{tab:exp2_search}
\begin{tabular}{@{}llccc@{}}
\toprule
$k$ & Method & Plan-only & Full search & Mean steps \\
\midrule
2 & Action-anchored & ---   & \textbf{1.000} & \textbf{86.4} \\
  & V-JEPA~2        & 0.870 & 0.940 & 141.2 \\
  & TD-MPC2         & 0.797 & 0.767 & 234.7 \\
  & Symmetry-blind  & ---   & 0.643 & 406.0 \\
\midrule
3 & Action-anchored & ---   & \textbf{1.000} & \textbf{113.4} \\
  & V-JEPA~2        & 0.657 & 0.890 & 273.6 \\
  & TD-MPC2         & 0.460 & 0.443 & 565.1 \\
  & Symmetry-blind  & ---   & 0.507 & 570.6 \\
\midrule
4 & Action-anchored & ---   & \textbf{1.000} & \textbf{140.7} \\
  & V-JEPA~2        & 0.320 & 0.830 & 393.4 \\
  & TD-MPC2         & 0.183 & 0.150 & 862.4 \\
  & Symmetry-blind  & ---   & 0.337 & 780.7 \\
\bottomrule
\end{tabular}
\end{table}

As $k$ increases from $2$ to $4$, searching within the $288$-state quotient space allows action-anchored coding to reach $100\%$ of unseen targets in $86.4\text{--}140.7$ mean steps, whereas both world models degrade steadily. Under native goal planning (\emph{plan-only}), success drops from $87.0\%$ to $32.0\%$ for V-JEPA~2 and from $79.7\%$ to $18.3\%$ for TD-MPC2, partly because $28.7\%$ and $24.3\%$ of their respective planning moves are wasted on perceptually inconsequential actions such as rotating the sphere. Switching to a similar search strategy in each model's latent space once native planning stalls lifts V-JEPA~2 ($94.0\%$ to $83.0\%$ from $k = 2$ to $4$), yet still requires $1.6\times$ to $2.8\times$ as many steps as action-anchored coding. For TD-MPC2, where unseen multi-object combinations are poorly separated in latent space, \emph{plan+explore} drops from $76.7\%$ to $15.0\%$ success, falling below the symmetry-blind baseline at $k = 3$ and $4$.

\section*{Discussion}

An inside-out view offers a different way to think about cognition, asking what challenges an individual faces without an external frame, how local interactions assemble into a global whole, and how external reality can be represented from within \cite{poincare1905,buzsaki2019}.
The core principle in this work is to anchor sensation onto the structure inherent in action: whenever sensory variation obeys the same composition laws as action, action itself explains sensory change.

This anchoring accounts for the structural advantages observed here: action-group structure supports path composition, autonomous inter-module alignment, and rapid adaptation via perceptual re-anchoring, while interaction loops represent external objects directly through interaction symmetries rather than static appearance. To some extent, this also offers a mathematical answer to what embodiment means \cite{varela1991,rafiee2026}: a body is far more than an interface for collecting external data, serving instead as the structural anchor upon which cognition is built.

Extracting information by closing relational loops has deep interdisciplinary roots, spanning variable elimination in algebra and geometry \cite{hilbert1890,wu1978}, holonomy and sheaf consistency across local patches \cite{singer2012,hansen2019,ghrist2025}, and biological theories in which semantic loop closure stabilizes symbolic organization within physical dynamics \cite{pattee1995,lopezdiaz2025}. Because the present framework presupposes only distinguishable information nodes, estimates defined on those nodes, and known local relations between neighbors, each ingredient admits reinterpretation across domains, making the framework generally applicable to processes facing the same challenge of building global structure from local relations without an external frame.

The theory yields several biological predictions: some support existing conclusions and hold potential for theoretical modeling, whereas others await further experimental testing. First, sensation is not intrinsically partitioned into modalities; rather, modal experience arises from regularities in sensorimotor loops, and changes in those loops can reshape or convert modalities \cite{oregan2001}, supporting observations of visual-like spatial perception during tactile or auditory sensory substitution in blind individuals \cite{bachyrita1969,amedi2007,striemamit2012}. Second, because global estimation is built from a body's own sensorimotor loops, species with different morphologies and action repertoires should construct distinct subjective spaces within the same physical habitat, which may provide a model for von Uexk\"ull's \emph{Umwelt} \cite{uexkull2010} and is supported by biological evidence contrasting volumetric place fields in flying bats and climbing rats \cite{yartsev2013,grieves2020}. Third, biological systems encoding non-Abelian relations are predicted to adopt coupled block representations like Peter--Weyl blocks. If an organism constructs a cognitive map that admits global frame shifts, forming the same map from any local starting point, its code has to be closed under both left and right multiplication, keeping blocks coupled; on $\mathrm{SO}(3)$, 3D head-direction coding would thus resist decoupling into independent rings. Although partial azimuth--tilt separability in terrestrial mammals \cite{finkelstein2015,page2018,laurens2018,laurens2026} may reflect symmetry breaking by gravity, whether full block coupling holds when gravity cues are removed, such as in microgravity, awaits experimental tests.

Several limitations mark clear directions for extension. Algebraically, the present formulation is restricted to finite or compact groups and assumes globally invertible actions; accommodating unbounded non-compact actions, boundaries, and obstacles calls for extending the algebra beyond compact groups and from groups to groupoids \cite{habas2020}. Regarding perception, sensory observations serve here solely to detect loop closure and are therefore reduced to binary recurrence tests, deliberately setting aside concrete intra-percept attributes such as visual similarity. Although this design decouples the relational manifold from sensory content, how to organize rich within-percept information atop that manifold remains an open question. Finally, in combinatorial search, even when learned symmetry yields full success, search trajectories remain much longer than shortest paths; goal heuristics were omitted here to isolate the effect of symmetry alone, leaving open how an inside-out system might develop goals, selective attention, and intrinsic motivation.

\matmethods{

\textbf{Test 1.}
In MuJoCo, three $600{,}000$-step streams span phases \textsf{P0}--\textsf{P5} ($200\text{k}, 100\text{k}, 50\text{k}, 100\text{k}, 50\text{k},$ and $100\text{k}$ movements) using $10$ discrete actions: six $\pm 30^\circ$ intrinsic eye rotations, two $\pm 30^\circ$ arm steps, and two $\pm 60^\circ$ wrist rolls. Models receive only the movement and an unlabeled whole percept ($32\times 32$ RGB image plus $6\times 4$ tactile array, Gaussian noise $\sigma = 0.01$). Loop closure triggers when visual and tactile root-mean-square (RMS) differences both fall below fixed thresholds set at the $99$th-percentile static-posture noise fluctuation ($\varepsilon_{\mathrm{img}} = 0.01455$, $\varepsilon_{\mathrm{touch}} = 0.01784$); one-to-one posture correspondence ($F = 0$) is confirmed experimentally as all closed loops relax to zero residual energy ($\mathcal{E} < 10^{-6}$). The action-anchored model encodes $G = \mathrm{SO}(3)\times C_{12}\times C_6$ faithfully with $114$ real irreducible blocks ($\mathrm{SO}(3)$ blocks $l \le 2$ tensored with all $38$ real harmonics of $C_{12}\times C_6$; heat-kernel weight $\tau = 0.3$), relaxing every $10{,}000$ steps and planning via the shortest move sequence minimizing consistency energy (Eq.~\ref{eq:plan_exp1}). Official TD-MPC2 and V-JEPA~2 pipelines underperformed (success rates of $0.28$ and $0.27$ on Return at \textsf{P0} end) due to visual--tactile domain mismatch and rounding errors when snapping continuous proposals to discrete actions. Both baselines were therefore rebuilt with end-to-end encoders (vision CNN plus touch MLP). Because each action's group transformation is given as a prior in the action-anchored model, fair comparison is ensured by providing the world models with $5$-dimensional action displacements across the five movement axes---intrinsic eye $x$-, $y$-, and $z$-rotations, arm rotation angle, and wrist roll angle. Both world models plan over a $3$-step lookahead ($512$ sampled sequences, $64$ elites) via the Cross-Entropy Method (CEM, minimizing goal-embedding $L_1$ distance in V-JEPA~2) or Model Predictive Path Integral control (MPPI, maximizing predicted reward and value in TD-MPC2). Across $112$ checkpoints ($100$ trials per task and seed), T1 and T2 require the active effector to be visible within $15^\circ$ of gaze, and Return requires $< 10^\circ$ eye error with exact arm--wrist match. A $d + 2$ step budget accommodates occasional noise-induced recognition misses (action-anchored coding reaches $1.00 \pm 0.00$ across tasks on the $94.9\%$ of trials with recognized starts); extending the world models' lookahead to $5$ or $8$ steps alters accuracy by $\le 2.0$ percentage points across tasks, as $61\%\text{--}95\%$ of failed trajectories oscillate back and forth rather than progressing.

\textbf{Test 2.}
Three MuJoCo streams each record $1{,}700$ single-object stretches of $12$ quarter-turns ($20{,}400$ movements across $24$ motor rotations of $\pm 90^\circ$ generating $G = O^4$) over four objects (cup, vase, tetrahedron, and sphere), providing only unlabeled $48\times 192$ RGB images ($\sigma = 0.01$; recurrence threshold $\varepsilon_{\mathrm{img}} = 0.01999$, fixed midway between static noise and minimum cross-appearance difference). The action-anchored model retains all $625$ real irreducible blocks of $O^4$ ($\tau = 0.3$) and runs parallel local relaxation updates (Eq.~\ref{eqn:dynamics}) to convergence. On the settled base-pose code $M_{v_1}$, motor sequences whose transformed codes differ by at most $1\%$ of each block's initial Frobenius norm are identified as equivalent, enabling plan reduction and grouping equivalent poses for unseen-target search ($k \in \{2,3,4\}$, $100$ trials per $k$ and seed, budget $B = 1{,}000$ steps; the symmetry-blind baseline runs the same search over all $331{,}776$ unreduced poses). Never having encountered these multi-object target images during learning---and without using the goal image to guide action selection---the action-anchored model searches purely within its internal quotient space via breadth-first shortest paths to the nearest unvisited equivalence class. V-JEPA~2 and TD-MPC2 retain their Test~1 architectures, replacing the multimodal input with a vision-only CNN encoder paired with $12$-dimensional action displacements ($3$ axes $\times 4$ mounts). For unseen-target search, the world models receive the freshly rendered target image at trial start alongside live camera images after each move, and are evaluated under two protocols: pure goal-directed planning (\emph{plan-only}) and goal planning followed by active search upon stagnation (\emph{plan+explore}). Under \emph{plan-only}, V-JEPA~2 plans toward the target embedding via CEM ($3$-step lookahead, $512$ samples, $64$ uniform elites, $8$ iterations) and halts early if no imagined rollout reduces $L_1$ distance below the current view's distance, whereas TD-MPC2 plans on joint current--target latents via MPPI ($3$-step lookahead, $512$ samples including $24$ policy-prior rollouts, $64$ temperature-weighted elites, $6$ iterations) over the full budget without a stopping rule. Under \emph{plan+explore}, each newly visited visual appearance appends its latent state to an episodic memory; once \emph{plan-only} halts (V-JEPA~2) or fails to visit a new visual appearance for $10$ consecutive moves (both models), control switches to imagination-guided exploration. During exploration, both models run uniform-elite CEM ($3$-step lookahead, $512$ samples, $64$ elites; $8$ iterations in V-JEPA~2, $6$ iterations with policy priors and temperature weighting disabled in TD-MPC2) on live observations, selecting sequences whose $3$-step predicted rollouts maximize nearest-neighbor $L_1$ distance to all embeddings stored in episodic memory. All trials succeed at the first step whose live image matches the target image ($\mathrm{RMS}_{\mathrm{img}} < \varepsilon_{\mathrm{img}}$).

}

\showmatmethods{} % Display the Materials and Methods section

\dataavail{Project codes are publicly available at \url{https://github.com/0AegisShield0/Action-anchored-code-from-inside-out} (additional experimental details and baseline controls are provided in \textit{SI Appendix}).}

\acknow{The authors thank Sihai Yang for constructive suggestions and evaluation on potential biological applications of the theory, and Jean Laurens and Dora Angelaki for valuable conceptual and methodological discussions, as well as for generously sharing head-direction cell data that enabled preliminary validation of the theoretical predictions.
This work was supported by the Fundamental and Interdisciplinary Disciplines Breakthrough Plan of the Ministry of Education of China and the Nanjing University Integrated Research Platform of the Ministry of Education of China.}

\showacknow{} % Display the acknowledgments section

% \clearpage
% \bibsplit[27]
%Use \bibsplit to split the references from the body of the text. Value "[3]" represents the number of reference in the left column (Note: Please avoid single column figures & tables on this page.)

% Bibliography
\bibliography{reference}

\clearpage


\section*{Supplementary material}

## Supporting Information

# Action as anchor: Constructing global structure through closed loops from the inside-out


Siyi Lyu and Feng Yan[1]

[1]Corresponding author. E-mail: fyan@nju.edu.cn


---

## S1. Mathematical Theory and Proofs

This section provides the mathematical formulation and proofs supporting the Theory section of the main text. Moving from abstract loop consistency to concrete network dynamics, the exposition is organized into four parts:

- **Section S1.1 (Sheaf-theoretic formalization):** Inside-out encoding on a directed sensorimotor multigraph $X = (V, E)$ is formalized in terms of network $G$-torsors and non-Abelian graph cohomology, showing how closed-loop holonomy $H \leq G$ governs whether local relational transitions glue into a single-valued global section ($H = \{1_G\}$) or factor through a quotient coset space $H\backslash G$ ($H \neq \{1_G\}$).
- **Section S1.2 (Mathematical formulation of assumptions):** Assumptions (i)–(iv) of the main text—faithfulness, isometric equivariance, absence of an absolute reference frame, and pairwise transition agreement—are translated into explicit algebraic constraints on a finite-dimensional real coding space.
- **Section S1.3 (Derivation of the group representation):** From these assumptions, the pairwise edge overlap is proved to be a class function on $G$, the coding space is constructed from real orthogonal Peter–Weyl irreducible representations (Eq. 1 of the main text), and the multiplicity lower bound $m_\mu \geq n_\mu$ is established on real-type channels, ruling out decoupled planar-ring or single-column vector codes for 3D rotations $\mathrm{SO}(3)$.
- **Section S1.4 (Consistency energy, loop mismatch, and online dynamics):** Using the resulting square-block representation, the consistency energy $\mathcal{E}(X)$ and loop mismatch $F$ (Eqs. 2–3 of the main text) are derived together with their gauge invariance and global-section criterion, and the local settling dynamics (Eq. 4 of the main text) are proved to monotonically decrease unweighted consistency energy and admit a quotient fixed point on $H\backslash G$ that collapses obstructed channel dimensions to rank $f_\mu$ with residual mismatch $F$.

**S1.1 Sheaf-Theoretic Formalization.** On a directed sensorimotor multigraph $X = (V, E)$, where vertices represent percepts and directed edges record motor actions from a group $G$, inside-out encoding assigns an internal estimate to each percept from relational transitions alone. Intuitively, these local estimates exhibit two properties: actions in $G$ transform the possible estimates at each percept and transition, and this transformation is both transitive and free—at any percept, any two estimates are related by an action in $G$, while no percept carries a built-in origin.

To capture these properties mathematically, the local estimate space is modeled as a $G$-torsor (principal homogeneous space) and formalized on $X$ via network sheaf theory (1). Under this formalization, vertex stalks (and 0-cochains) describe the candidate estimates at percepts, edge transitions (1-cocycles and restriction maps) describe the motor actions linking percepts, and sheaf cohomology describes loop-based encoding: forming a consistent one-to-one code across $X$ corresponds to the existence of a global section, whereas mismatch around closed loops corresponds to a cohomological obstruction.

**Definition S1 (Network Sheaf and Constant Sheaf).** Let $X = (V, E)$ be a directed multigraph in which each oriented edge $e \in E$ has source $u = \mathrm{src}(e) \in V$ and target $v = \mathrm{dst}(e) \in V$, written $e : u \to v$. A network sheaf $\mathcal{F}$ on $X$ with values in a category $\mathsf{C}$ (such as sets or groups) consists of:

- a vertex stalk $\mathcal{F}(v) \in \mathsf{C}$ assigned to each vertex $v \in V$;
- an edge stalk $\mathcal{F}(e) \in \mathsf{C}$ assigned to each edge $e \in E$;
- source and target restriction maps $\mathcal{F}_{\mathrm{src},e} : \mathcal{F}(u) \to \mathcal{F}(e)$ and $\mathcal{F}_{\mathrm{dst},e} : \mathcal{F}(v) \to \mathcal{F}(e)$ for each edge $e : u \to v$ in $E$.

In what follows, structures on $X$ are defined with respect to the constant sheaf $\underline{G}$ associated with $G$:

$$\underline{G}(v) = G, \qquad \underline{G}(e) = G, \qquad \underline{G}_{\mathrm{src},e} = \underline{G}_{\mathrm{dst},e} = \mathrm{id}_G \qquad (\forall v \in V,\ e \in E). \tag{[S1]}$$

**Definition S2 (Network $G$-Torsor and Global Section).** A network $G$-torsor $\mathcal{P}$ over $X$ is a network sheaf of sets equipped with a right $G$-action on its stalks satisfying:

- every vertex stalk $\mathcal{P}(v)$ and edge stalk $\mathcal{P}(e)$ is non-empty, with group actions $\mathcal{P}(v) \times G \to \mathcal{P}(v)$ and $\mathcal{P}(e) \times G \to \mathcal{P}(e)$ written $(p, g) \mapsto p \cdot g$;
- the action on each stalk is free and transitive: for any $p, p'$ in the same stalk, there exists a unique $g \in G$ such that

$$p \cdot g = p' \qquad (\text{in particular, } p \cdot g = p \implies g = 1_G); \tag{[S2]}$$

- every restriction map is $G$-equivariant:

$$\mathcal{P}_{\bullet,e}(p \cdot g) = \mathcal{P}_{\bullet,e}(p) \cdot g \qquad \big(\forall e \in E,\ \bullet \in \{\mathrm{src}, \mathrm{dst}\},\ g \in G\big). \tag{S3}$$

A global section of $\mathcal{P}$ is an assignment $\sigma = (\sigma_v)_{v \in V} \in \prod_{v \in V} \mathcal{P}(v)$ whose restrictions agree across every oriented edge $e : u \to v$ in $E$:

$$\mathcal{P}_{\mathrm{src},e}(\sigma_u) = \mathcal{P}_{\mathrm{dst},e}(\sigma_v). \tag{S4}$$

A network $G$-torsor $\mathcal{P}$ is trivial (isomorphic to $\underline{G}$) if and only if it admits a global section.

**Definition S3 (Non-Abelian Cochains, Coboundaries, and First Cohomology).** With respect to $\underline{G}$, the 0-cochain space of vertex estimates and the 1-cochain space of edge actions on $X$ are

$$C^0(X; G) = \prod_{v \in V} G, \qquad C^1(X; G) = \prod_{e \in E} G. \tag{S5}$$

Because a graph $X$ is 1-dimensional and contains no 2-cells, every 1-cochain $\eta = (\eta_e)_{e \in E}$ is automatically a 1-cocycle, $Z^1(X; G) = C^1(X; G)$. The multiplicative coboundary map $\delta : C^0(X; G) \to C^1(X; G)$ sends $g = (g_v)_{v \in V}$ to

$$(\delta g)_e = g_u^{-1} g_v \qquad (\forall e : u \to v \in E). \tag{S6}$$

Two 1-cocycles $\eta, \eta' \in Z^1(X; G)$ are cohomologous ($\eta \sim \eta'$) if there exists $\xi = (\xi_v)_{v \in V} \in C^0(X; G)$ (a local change of reference element at each vertex) such that

$$\eta'_e = \xi_u^{-1} \eta_e \xi_v \qquad (\forall e : u \to v \in E), \tag{S7}$$

defining the first cohomology pointed set $H^1(X; G) = Z^1(X; G)/{\sim}$, whose trivial class is the coboundary set $\mathrm{im}(\delta)$. Each action cocycle $\eta \in Z^1(X; G)$ constructs an explicit network $G$-torsor $\mathcal{P}_\eta$ with stalks $\mathcal{P}_\eta(v) = \mathcal{P}_\eta(e) = G$, right action $(p, h) \mapsto ph$, and restriction maps on $e : u \to v$ given by

$$(\mathcal{P}_\eta)_{\mathrm{src},e}(p) = p, \qquad (\mathcal{P}_\eta)_{\mathrm{dst},e}(p) = \eta_e p. \tag{S8}$$

Setting $g_v = \sigma_v^{-1}$, $\mathcal{P}_\eta$ admits a global section $\sigma$ if and only if $\eta = \delta g$, i.e.,

$$g_u \eta_e = g_v \qquad (\forall e : u \to v \in E), \tag{S9}$$

which is unique up to a global left shift $g_v \mapsto k g_v$ ($k \in G$).

For a connected multigraph $X$ with base vertex $v_1 \in V$, network $G$-torsors are classified through the fundamental group $\pi_1(X, v_1)$ of closed loops based at $v_1$ (1):

$$\{\text{isomorphism classes of network } G\text{-torsors over } X\} \longleftrightarrow H^1(X; G) \cong \mathrm{Hom}\big(\pi_1(X, v_1), G\big)/G. \tag{S10}$$

Here $\eta$ induces a homomorphism $\rho_\eta : \pi_1(X, v_1) \to G$ sending each closed loop $\gamma = (e_1, \ldots, e_L)$ based at $v_1$ to its accumulated loop action (with reverse edge traversal contributing $\eta_e^{-1}$),

$$h_\gamma = \eta_{e_1} \cdots \eta_{e_L} \in G, \qquad H = \mathrm{im}(\rho_\eta) = \langle h_\gamma \rangle \leq G, \tag{S11}$$

where $H$ is the holonomy subgroup generated by all closed loops, and division by $G$ mods out conjugation $h_\gamma \mapsto k h_\gamma k^{-1}$ due to the choice of base vertex and initial frame. Equation S10 yields two regimes:

1. **Trivial holonomy ($H = \{1_G\}$):** Every closed loop on $X$ composes to $h_\gamma = 1_G$ (which also holds trivially on any loop-free tree). Then $\rho_\eta$ is trivial, $\eta \in \mathrm{im}(\delta)$, and $\mathcal{P}_\eta$ admits a global section satisfying $g_u \eta_e = g_v$ on all edges, unique up to a global shift $g_v \mapsto k g_v$.
2. **Non-trivial holonomy ($H \neq \{1_G\}$):** Some closed loop returns to the same vertex with $h_\gamma \neq 1_G$. Then $\eta \notin \mathrm{im}(\delta)$, so $\mathcal{P}_\eta$ is non-trivial and admits no single-valued global section in $G$. Passing to the coset space $H \backslash G$ factors out $H$ and yields a well-defined global assignment across $H \backslash G$ (comprising $[G : H] = |G|/|H|$ coset classes when $G$ is finite) up to global shift.

**S1.2 Mathematical Formulation of Assumptions.** Section S1.1 formalized inside-out encoding in terms of network $G$-torsors and cohomological consistency on $X = (V, E)$. To turn these formal structures into a computable model, vertex estimates and edge actions are realized in a finite-dimensional real vector space under explicit mathematical constraints. Below is the axiomatic form of Assumptions (i)–(iv) from the main text; from these assumptions, Section S1.3 derives the concrete group representation and its structural properties, and Section S1.4 derives the consistency energy functional and its properties.

Let $G$ be a finite or compact group, and let $\mathcal{C} \cong \mathbb{R}^N$ be a finite-dimensional vector space equipped with the standard inner product $\langle x, y \rangle = x^\top y$ and norm $\|x\| = \sqrt{\langle x, x \rangle}$. Each estimate $g \in G$ is encoded by a non-zero real pattern $a(g) \in \mathcal{C}$ (writing $a_v \in \mathcal{C}$ for the pattern assigned to vertex $v \in V$, with $a_v = a(g_v)$ when $v$ holds estimate $g_v \in G$), and each action $\eta \in G$ acts on $\mathcal{C}$ through an operator $T(\eta) : \mathcal{C} \to \mathcal{C}$. Assumptions (i)–(iv) are formulated as follows:

- **Assumption (i) (Faithfulness):** Distinct group estimates are encoded by distinct patterns:

$$a(g) = a(g') \implies g = g' \qquad (\forall g, g' \in G). \tag{S12}$$

- **Assumption (ii) (Isometric equivariance):** Executing an action $\eta \in G$ transforms the pattern via a linear map $T(\eta)$ determined by $\eta$ alone, while preserving the real inner product without gain:

$$a(g\eta) = T(\eta)a(g), \qquad \langle T(\eta)x, T(\eta)y \rangle = \langle x, y \rangle \qquad (\forall g, \eta \in G,\ x, y \in \mathcal{C}). \tag{S13}$$

  Equivalently, $T(\eta)$ is an orthogonal transformation satisfying $T(\eta)^\top T(\eta) = I_N$.

- **Assumption (iii) (No absolute frame):** The total interaction energy across $X$ remains unchanged if every vertex estimate is shifted on the left by a common group element $k \in G$:

$$g_v \mapsto k g_v \qquad (\forall v \in V,\ k \in G). \tag{S14}$$

- **Assumption (iv) (Transition agreement):** Adjacent vertices interact across each directed edge $e = (u, v, \eta_e) \in E$ through a pairwise bilinear coupling with edge confidence $J_e > 0$,

$$E_e(a_u, a_v) = -J_e \langle T(\eta_e)a_u, a_v \rangle \qquad (J_e > 0), \tag{S15}$$

  which, for equal-norm patterns ($\|a_u\| = \|a_v\|$), attains its minimum (maximal agreement) if and only if the action-transformed pattern at $u$ equals the pattern at $v$:

$$T(\eta_e)a_u = a_v. \tag{S16}$$

### S1.3 Derivation of the Group Representation.

Assumptions (i)–(iv) in Section S1.2 place several algebraic constraints on the action operator $T(\eta)$ and on how local estimates overlap across edges. Three direct consequences follow first. Without loss of generality, $\mathcal{C} \cong \mathbb{R}^N$ is restricted to the active coding subspace $\text{span}\{a(g) : g \in G\}$.

**Lemma S1 ($T(\eta)$ as an Orthogonal Anti-Representation).** Define the base pattern at the group identity as $c := a(1_G) \in \mathcal{C}$. Under Assumption (ii):

1. Every encoded estimate lies on the $T$-orbit of the single vector $c$:

$$a(g) = T(g)c \qquad (\forall g \in G). \tag{S17}$$

2. $T$ acts on $\mathcal{C}$ as an orthogonal anti-representation:

$$T(\eta\eta') = T(\eta')T(\eta), \qquad T(\eta)^\top = T(\eta^{-1}) \qquad (\forall \eta, \eta' \in G). \tag{S18}$$

*Proof.* For (1), setting $g = 1_G$ and $\eta = g$ in Eq. S13 gives $a(g) = a(1_G g) = T(g)a(1_G) = T(g)c$. For (2), applying Eq. S13 twice to $a(g(\eta\eta')) = a((g\eta)\eta')$ yields

$$T(\eta\eta')a(g) = a(g\eta\eta') = T(\eta')a(g\eta) = T(\eta')T(\eta)a(g) \qquad (\forall g, \eta, \eta' \in G). \tag{S19}$$

Because $\{a(g) : g \in G\}$ spans $\mathcal{C}$, $T(\eta\eta') = T(\eta')T(\eta)$ and $T(1_G) = I_N$. Consequently, $T(\eta^{-1})T(\eta) = T(\eta\eta^{-1}) = T(1_G) = I_N$, while orthogonality from Assumption (ii) gives $T(\eta)^\top T(\eta) = I_N$. Uniqueness of the matrix inverse implies $T(\eta)^\top = T(\eta)^{-1} = T(\eta^{-1})$. □

**Lemma S2 (Edge Overlap Depends Only on the Edge Residual).** For any directed edge $e = (u, v, \eta_e) \in E$ with vertex estimates $g_u, g_v \in G$, define the edge residual $r_e := g_v(g_u\eta_e)^{-1} \in G$ (so $r_e = 1_G$ if and only if $g_u\eta_e = g_v$). Under Assumptions (ii) and (iv), the bilinear edge overlap depends solely on $r_e$:

$$\langle T(\eta_e)a(g_u), a(g_v) \rangle = \varphi(r_e), \qquad \text{where } \varphi(r) := \langle c, T(r)c \rangle. \tag{S20}$$

*Proof.* Substituting $a(g_u) = T(g_u)c$ and $a(g_v) = T(g_v)c$ and applying Eq. S18 ($T(\eta_e)T(g_u) = T(g_u\eta_e)$ and $T(h)^\top = T(h^{-1})$) gives

$$\begin{aligned}
\langle T(\eta_e)a(g_u), a(g_v) \rangle &= \langle T(\eta_e)T(g_u)c, T(g_v)c \rangle = \langle T(g_u\eta_e)c, T(g_v)c \rangle \\
&= c^\top T(g_u\eta_e)^\top T(g_v)c = c^\top T\big((g_u\eta_e)^{-1}\big)T(g_v)c \\
&= c^\top T\big(g_v(g_u\eta_e)^{-1}\big)c = \langle c, T(r_e)c \rangle = \varphi(r_e).
\end{aligned} \tag{S21}$$

□

**Lemma S3 (Frame Invariance Forces a Class Function).** Under Assumptions (ii)–(iv), the overlap function $\varphi : G \to \mathbb{R}$ must be a class function on $G$:

$$\varphi(r) = \varphi(krk^{-1}) \qquad (\forall k, r \in G). \tag{S22}$$

*Proof.* Under a global left shift of all vertex estimates by $k \in G$ ($g_u \mapsto kg_u$ and $g_v \mapsto kg_v$, Eq. S14), the edge residual $r_e = g_v(g_u\eta_e)^{-1}$ transforms by conjugation:

$$r_e \mapsto r'_e = (kg_v)(kg_u\eta_e)^{-1} = kg_v(g_u\eta_e)^{-1}k^{-1} = kr_ek^{-1}. \tag{S23}$$

By Assumption (iii), the pairwise edge energy $E_e = -J_e\varphi(r_e)$ ($J_e > 0$) must remain unchanged under any global shift $k \in G$ across arbitrary sensorimotor graphs (in particular, on a single-edge graph) and state assignments $(g_u, g_v, \eta_e)$. Since $r_e$ ranges over all elements $r \in G$, invariance requires $\varphi(r) = \varphi(krk^{-1})$ for all $k, r \in G$. $\square$

Lemma S3 requires a representation whose states distinguish conjugate elements (Assumption (i)) while its bilinear overlap remains conjugate-invariant. Defining $\pi(g) := T(g^{-1}) = T(g)^\top$, Eq. S18 implies $\pi(gh) = T((gh)^{-1}) = T(h^{-1}g^{-1}) = T(g^{-1})T(h^{-1}) = \pi(g)\pi(h)$, so $\pi$ is a finite-dimensional orthogonal representation of $G$ (assumed continuous when $G$ is a compact topological group). To construct a real coding space $\mathcal{C}$ meeting these requirements, the elementary irreducible building blocks provided by the Peter–Weyl theorem for finite or compact groups (2) are expressed in real orthogonal form $\pi_\mu : G \to O(n_\mu)$, and $\mathcal{C}$ is assembled as a finite direct sum of pairwise inequivalent channels $\mu \in \hat{\Lambda}$:

$$\mathcal{C} \cong \bigoplus_{\mu\in\hat{\Lambda}} V^\mu \otimes \mathbb{R}^{m_\mu} \cong \bigoplus_{\mu\in\hat{\Lambda}} \mathbb{R}^{n_\mu \times m_\mu}, \tag{S24}$$

where $n_\mu = \dim V^\mu$ is the dimension of channel $\mu$ and $m_\mu \geq 1$ is its multiplicity, so each channel holds an $n_\mu \times m_\mu$ real matrix (with non-zero base component $C_\mu \in \mathbb{R}^{n_\mu \times m_\mu}$ of $c = a(1_G)$ transformed via $C_\mu \mapsto \pi_\mu(r)C_\mu$). Under this construction, Assumption (i) (faithfulness) requires that no non-identity group element acts trivially across all selected channels::

$$\bigcap_{\mu\in\hat{\Lambda}} \ker \pi_\mu = \{1_G\}. \tag{S25}$$

**Lemma S4 (Equivalence of Class-Function Conditions for $T$ and $\pi$).** Define $\psi(r) := \langle c, \pi(r)c\rangle$ for $r \in G$. Then $\varphi(r) = \langle c, T(r)c\rangle$ is a class function on $G$ if and only if $\psi(r)$ is a class function on $G$.

*Proof.* Since $\pi(r^{-1}) = T(r)$, $\varphi(r) = \langle c, \pi(r^{-1})c\rangle = \psi(r^{-1})$. For any $k, r \in G$,

$$\varphi(krk^{-1}) = \psi\big((krk^{-1})^{-1}\big) = \psi(kr^{-1}k^{-1}). \tag{S26}$$

Because $r \mapsto r^{-1}$ is a bijection on $G$, $\varphi(krk^{-1}) = \varphi(r)$ holds for all $k, r \in G$ if and only if $\psi(krk^{-1}) = \psi(r)$ holds for all $k, r \in G$. $\square$

**Theorem S1 (Class-Function Condition and Multiplicity Lower Bound).** Under the decomposition in Eq. S24, let $P_\mu := C_\mu C_\mu^\top \in \mathbb{R}^{n_\mu \times n_\mu}$ for each active channel $\mu \in \hat{\Lambda}$ ($C_\mu \neq 0$):

1. If $P_\mu = w_\mu I_{n_\mu}$ with $w_\mu > 0$ for every $\mu \in \hat{\Lambda}$, then $\psi$ is a class function on $G$.
2. Conversely, if $\psi$ is a class function on $G$, then for every real-type irreducible channel $\mu \in \hat{\Lambda}$ (satisfying $\mathrm{End}_G(V^\mu) = \mathbb{R}I_{n_\mu}$),

$$P_\mu = C_\mu C_\mu^\top = w_\mu I_{n_\mu} \qquad (w_\mu > 0), \tag{S27}$$

and consequently

$$m_\mu \geq n_\mu. \tag{S28}$$

*Proof.* Expanding $\psi(r)$ across channels gives

$$\psi(r) = \sum_{\mu\in\hat{\Lambda}} \mathrm{tr}\big[C_\mu^\top \pi_\mu(r)C_\mu\big] = \sum_{\mu\in\hat{\Lambda}} \mathrm{tr}\big[\pi_\mu(r)P_\mu\big]. \tag{S29}$$

For (1), substituting $P_\mu = w_\mu I_{n_\mu}$ into Eq. S29 yields $\psi(r) = \sum_{\mu\in\hat{\Lambda}} w_\mu \,\mathrm{tr}\, \pi_\mu(r)$; since each character satisfies $\mathrm{tr}\, \pi_\mu(krk^{-1}) = \mathrm{tr}[\pi_\mu(k)\pi_\mu(r)\pi_\mu(k)^{-1}] = \mathrm{tr}\, \pi_\mu(r)$, $\psi$ is a class function.

For (2), if $\psi(krk^{-1}) = \psi(r)$ for all $k, r \in G$, cyclic invariance of the trace gives

$$0 = \psi(r) - \psi(krk^{-1}) = \sum_{\mu\in\hat{\Lambda}} \mathrm{tr}\Big(\pi_\mu(r)\big[P_\mu - \pi_\mu(k^{-1})P_\mu\pi_\mu(k)\big]\Big) \qquad (\forall k, r \in G). \tag{S30}$$

By matrix-coefficient orthogonality across inequivalent channels (3, 4) and the Wedderburn–Burnside density theorem on real-type irreducible representations (4, 5) ($\mathrm{span}_{\mathbb{R}}\{\pi_\mu(r) : r \in G\} = \mathbb{R}^{n_\mu \times n_\mu}$), the matrix $X_k := P_\mu - \pi_\mu(k^{-1})P_\mu\pi_\mu(k)$ is orthogonal to all of $\mathbb{R}^{n_\mu \times n_\mu}$, so $\mathrm{tr}(X_k^\top X_k) = 0$ and $X_k = 0$. Thus $P_\mu\pi_\mu(k) = \pi_\mu(k)P_\mu$ for all $k \in G$. By Schur's lemma, $P_\mu = w_\mu I_{n_\mu}$, with $w_\mu > 0$ since $C_\mu \neq 0$ and $P_\mu$ is positive semidefinite. Taking matrix ranks yields

$$n_\mu = \mathrm{rank}(w_\mu I_{n_\mu}) = \mathrm{rank}(C_\mu C_\mu^\top) = \mathrm{rank}(C_\mu) \leq \min(n_\mu, m_\mu) \leq m_\mu. \tag{S31}$$

□

Together with Eq. S25, Theorem S1 constrains how non-Abelian action groups can be encoded. When $G$ is non-Abelian, any representation built solely from 1-dimensional blocks ($O(1)$) or independent $2 \times 2$ planar rotations ($\mathrm{SO}(2)$, i.e., decoupled ring codes) has a commutative image, forcing $[G, G] \subseteq \ker \pi$ and violating faithfulness (Eq. S25); moreover, whenever faithfulness requires a real-type channel with $n_\mu \geq 2$, Theorem S1(2) rules out single-column vector codes ($m_\mu = 1$). In particular, for 3D rotations $G = \mathrm{SO}(3)$, all continuous real irreducible representations are of real type with odd dimensions $n_l = 2l + 1 = 1, 3, 5, \ldots$ ($l = 0$ trivial) (4), so no non-trivial block of size $n_\mu \leq 2$ exists. Faithful encoding of $\mathrm{SO}(3)$ therefore cannot decouple into independent planar rings or single-column vectors: it requires blocks of dimension $n_\mu \geq 3$ with multiplicity $m_\mu \geq n_\mu$ (the smallest being a $3 \times 3$ block at $l = 1$), yielding the 3D head-direction coding prediction noted in the Discussion of the main text.

To obtain the explicit matrix expression of $M_v$ and $\Pi(\eta)$ in Eq. 1 of the main text, setting $m_\mu = n_\mu$ and $C_\mu = \sqrt{w_\mu}\, I_{n_\mu}$ ($w_\mu > 0$) across all selected channels $\mu \in \hat{\Lambda}$ satisfies Theorem S1(1). Under this choice, each vertex pattern $a_v \in \mathcal{C}$ consists of square blocks $A_v(\mu) \in \mathbb{R}^{n_\mu \times n_\mu}$ on which $T(\eta) = \pi(\eta^{-1}) = \pi(\eta)^\top$ acts from the left via $A_v(\mu) \mapsto \pi_\mu(\eta)^\top A_v(\mu)$. Rescaling and transposing each block converts this left action into the right-action block form used throughout the main text.

**Proposition S1 (Explicit Square-Block Form of $M_v$ and $\Pi(\eta)$).** For each vertex $v \in V$ and channel $\mu \in \hat{\Lambda}$, define the rescaled transposed block

$$M_v(\mu) := w_\mu^{-1/2} A_v(\mu)^\top \in \mathbb{R}^{n_\mu \times n_\mu}. \tag{S32}$$

Stacking all channels $\mu \in \hat{\Lambda}$ yields the explicit matrix representation in Eq. 1 of the main text:

$$M_v = \bigoplus_{\mu \in \hat{\Lambda}} M_v(\mu), \qquad \Pi(\eta) = \bigoplus_{\mu \in \hat{\Lambda}} \pi_\mu(\eta), \qquad T(\eta) : M_v \mapsto M_v \Pi(\eta). \tag{S33}$$

Under Eq. S33, a group estimate $g_v \in G$ is encoded by $M_v(\mu) = \pi_\mu(g_v) \in O(n_\mu)$; for a product group $G = G_1 \times \cdots \times G_j$, each joint orthogonal block can be formed from the real tensor product $\pi_{\mu_1} \otimes \cdots \otimes \pi_{\mu_j}$ (which is itself $\mathbb{R}$-irreducible whenever at most one factor is of non-real type, and otherwise decomposes orthogonally into $\mathbb{R}$-irreducible sub-blocks). Moreover, the Euclidean inner product on $\mathcal{C}$ becomes the weighted matrix inner product

$$\langle a_u, a_v \rangle = \langle M_u, M_v \rangle_W := \mathrm{tr}\big(W M_u^\top M_v\big) = \sum_{\mu \in \hat{\Lambda}} w_\mu \,\mathrm{tr}\big[M_u(\mu)^\top M_v(\mu)\big], \tag{S34}$$

where $W = \bigoplus_{\mu \in \hat{\Lambda}} w_\mu I_{n_\mu}$, and Eq. S33 satisfies Assumptions (i) and (ii) whenever $\hat{\Lambda}$ satisfies Eq. S25.

*Proof.* For an encoded group estimate $a(g_v) = T(g_v)c$, its $\mu$-th block prior to transposition is $A_\mu(g_v) = \pi_\mu(g_v)^\top C_\mu = \sqrt{w_\mu}\, \pi_\mu(g_v)^\top$, so $M_v(\mu) = w_\mu^{-1/2} A_\mu(g_v)^\top = \pi_\mu(g_v) \in O(n_\mu)$. Under an action $\eta \in G$, the update $A_v(\mu) \mapsto \pi_\mu(\eta)^\top A_v(\mu)$ transforms $M_v(\mu)$ to

$$w_\mu^{-1/2}\big(\pi_\mu(\eta)^\top A_v(\mu)\big)^\top = \big(w_\mu^{-1/2} A_v(\mu)^\top\big)\pi_\mu(\eta) = M_v(\mu)\pi_\mu(\eta), \tag{S35}$$

giving $T(\eta) : M_v \mapsto M_v \Pi(\eta)$. Substituting $A_v(\mu) = \sqrt{w_\mu}\, M_v(\mu)^\top$ into $\langle a_u, a_v \rangle$ and using $\mathrm{tr}(B) = \mathrm{tr}(B^\top)$ yields

$$\langle a_u, a_v \rangle = \sum_{\mu \in \hat{\Lambda}} \mathrm{tr}\big[A_u(\mu)^\top A_v(\mu)\big] = \sum_{\mu \in \hat{\Lambda}} w_\mu \,\mathrm{tr}\big[M_u(\mu) M_v(\mu)^\top\big] = \sum_{\mu \in \hat{\Lambda}} w_\mu \,\mathrm{tr}\big[M_u(\mu)^\top M_v(\mu)\big] = \langle M_u, M_v \rangle_W. \tag{S36}$$

Finally, Assumption (i) holds because $\Pi(g) = \Pi(g') \iff g^{-1}g' \in \bigcap_{\mu \in \hat{\Lambda}} \ker \pi_\mu = \{1_G\}$, and Assumption (ii) holds because $\Pi(g\eta) = \Pi(g)\Pi(\eta) = T(\eta)\Pi(g)$ and

$$\langle T(\eta)M_u, T(\eta)M_v \rangle_W = \sum_{\mu \in \hat{\Lambda}} w_\mu \,\mathrm{tr}\big[\pi_\mu(\eta)^\top M_u(\mu)^\top M_v(\mu)\pi_\mu(\eta)\big] = \langle M_u, M_v \rangle_W \tag{S37}$$

by cyclic trace invariance and $\pi_\mu(\eta)\pi_\mu(\eta)^\top = I_{n_\mu}$. □

**S1.4 Consistency Energy, Loop Mismatch, and Online Dynamics.** With vertex estimates and motor actions realized as square-block matrices $M_v$ and $\Pi(\eta)$ in Section S1.3, the network's objective and learning dynamics on $X = (V, E)$ take explicit matrix form. Below, the consistency energy $\mathcal{E}(X)$, the loop mismatch $F$, and the online graph-construction and settling updates are defined first, followed by the invariance properties of $\mathcal{E}(X)$ and $F$, and finally the proofs of monotonic energy descent and subspace collapse under the settling dynamics.

**Consistency energy $\mathcal{E}(X)$.** Substituting the representation $T(\eta_e)M_u = M_u\Pi(\eta_e)$ and the weighted inner product $\langle M_u\Pi(\eta_e), M_v \rangle_W = \mathrm{tr}[W(M_u\Pi(\eta_e))^\top M_v]$ (Eq. S34) into the pairwise edge coupling of Assumption (iv) (Eq. S15), shifting each edge term by

its exact-agreement baseline $\operatorname{tr}(WI) = \sum_{\mu\in\hat{\Lambda}} w_\mu n_\mu$, and weighting all $|E|$ experienced own-movement transitions equally ($J_e = 1/|E|$) yields the consistency energy in Eq. 2 of the main text:

$$
\begin{aligned}
\mathcal{E}(X) &= \frac{1}{|E|} \sum_{e=(u,v,\eta_e)\in E} \operatorname{tr}\Big(W\big[I - (M_u\Pi(\eta_e))^\top M_v\big]\Big) \\
&= \frac{1}{|E|} \sum_{e=(u,v,\eta_e)\in E} \sum_{\mu\in\hat{\Lambda}} w_\mu\Big(n_\mu - \operatorname{tr}\big[\pi_\mu(\eta_e)^\top M_u(\mu)^\top M_v(\mu)\big]\Big),
\end{aligned}
\tag*{[S38]}
$$

where $I = \bigoplus_{\mu\in\hat{\Lambda}} I_{n_\mu}$ and $W = \bigoplus_{\mu\in\hat{\Lambda}} w_\mu I_{n_\mu}$ ($w_\mu > 0$). Here $E$ denotes the multiset of all experienced own-movement transitions (equivalently, summing over distinct directed transitions weighted by their traversal counts $c_e$ with $\sum c_e = |E|$, including self-loops $u = v$ when an executed action leaves the percept unchanged).

**Loop mismatch $F$.** Let $H = \langle h_\gamma \rangle \leq G$ be the holonomy subgroup generated by the accumulated actions $h_\gamma = \eta_{e_1} \cdots \eta_{e_L}$ around closed sensory loops on $X$ (Section S1.1). Averaging the action operator $\Pi(h)$ over $H$ defines the subgroup-averaged operator $\overline{\Pi}_H$ and the per-channel character average $f_\mu$:

$$
\overline{\Pi}_H := \frac{1}{|H|} \sum_{h\in H} \Pi(h) = \bigoplus_{\mu\in\hat{\Lambda}} \overline{\pi}_{\mu,H}, \qquad f_\mu := \operatorname{tr}(\overline{\pi}_{\mu,H}) = \frac{1}{|H|} \sum_{h\in H} \operatorname{tr} \pi_\mu(h) \tag*{[S39]}
$$

(replacing $\frac{1}{|H|}\sum_{h\in H}$ by the normalized Haar integral $\int_{\overline{H}} (\cdot)\, dh$ over the topological closure $\overline{H} \leq G$ when $H$ is infinite). Measuring the weighted discrepancy between $I$ and $\overline{\Pi}_H$ gives the loop mismatch in Eq. 3 of the main text:

$$
F = \operatorname{tr}\big[W(I - \overline{\Pi}_H)\big] = \sum_{\mu\in\hat{\Lambda}} w_\mu (n_\mu - f_\mu). \tag*{[S40]}
$$

**Online graph growth and settling dynamics.** As sensorimotor transitions arrive sequentially, the graph $X = (V, E)$ and vertex codes $\{M_v\}_{v\in V}$ evolve through two alternating operations:

1. **Sequential initialization and extend / closure:** At the first percept $v_1$, the system initializes $V = \{v_1\}$, $E = \emptyset$, and $M_{v_1} = I$, whose squared Frobenius norm across all channels is

   $$
   \|M_{v_1}\|_F^2 = \sum_{\mu\in\hat{\Lambda}} \|I_{n_\mu}\|_F^2 = \sum_{\mu\in\hat{\Lambda}} n_\mu =: D. \tag*{[S41]}
   $$

   From the current percept $u \in V$, executing an action $\eta \in G$ that produces an unseen percept creates a new vertex $v$, records $(u, v, \eta)$ in $E$, and sets $M_v = M_u\Pi(\eta)$ (EXTEND, contributing zero discrepancy on the new edge); reaching a previously stored percept $v \in V$ appends $(u, v, \eta)$ to $E$ and closes a loop (a self-loop when $v = u$). If an unannounced external change produces a new percept without an executed action, the new vertex is initialized at $M_v = M_u$ with no action edge added.

2. **Local settling update:** At periodic settling intervals, each vertex $v \in V$ pools transport predictions from its incoming edges $(u, v, \eta) \in E$ and outgoing edges $(v, w, \eta) \in E$ with an inertial self-term $d_v M_v$, and normalizes the entire code back to Frobenius norm $\sqrt{D}$ (Eq. 4 of the main text):

   $$
   S_v = d_v M_v + \sum_{(u,v,\eta)\in E} M_u\Pi(\eta) + \sum_{(v,w,\eta)\in E} M_w\Pi(\eta)^\top, \qquad M_v \leftarrow \sqrt{D}\, \frac{S_v}{\|S_v\|_F}, \tag*{[S42]}
   $$

   where $d_v = |\{(u, v, \eta) \in E\}| + |\{(v, w, \eta) \in E\}|$ counts all experienced transitions entering or leaving $v$ (with each self-loop $(v, v, \eta)$ contributing to both sums and adding 2 to $d_v$), and $\|S_v\|_F = \big(\sum_{\mu\in\hat{\Lambda}} \|S_v(\mu)\|_F^2\big)^{1/2}$ is the Frobenius norm over the full multi-channel code (leaving $M_v$ unchanged if $d_v = 0$ or $\|S_v\|_F = 0$). Normalizing the full code globally constrains every vertex state to the fixed-norm sphere $\|M_v\|_F^2 = D$, on which consistent transport predictions preserve orthogonal blocks while conflicting loop predictions cancel within $S_v(\mu)$, as established below.

**Proposition S2 (Gauge Invariance and Cohomological Criterion of $\mathcal{E}(X)$ and $F$).** Let $X = (V, E)$ be a connected sensorimotor multigraph with holonomy subgroup $H \leq G$ and positive channel weights $w_\mu > 0$ ($\mu \in \hat{\Lambda}$).

1. **Edge-reversal symmetry and global frame invariance:** Reversing any transition $(u, v, \eta_e)$ to $(v, u, \eta_e^{-1})$ leaves its contribution to $\mathcal{E}(X)$ unchanged, and shifting all vertex codes on the left by a common group element $M_v \mapsto \Pi(k)M_v$ ($k \in G$) leaves $\mathcal{E}(X)$ invariant.

2. **Local gauge invariance:** Under any local change of vertex reference elements $\xi = (\xi_v)_{v\in V} \in C^0(X; G)$ transforming

   $$
   \eta_e \mapsto \xi_u^{-1}\eta_e\xi_v, \qquad M_v \mapsto M_v\Pi(\xi_v) \qquad \big(\forall e = (u, v, \eta_e) \in E,\ v \in V\big), \tag*{[S43]}
   $$

   $\mathcal{E}(X)$ remains invariant. Likewise, changing the base vertex $v_1$ or initial reference frame conjugates the holonomy subgroup $H \mapsto kHk^{-1}$ ($k \in G$) and leaves $f_\mu$ and $F$ invariant across the cohomology class in $H^1(X; G)$.

3. **Non-negativity and global-section criterion:** When vertices hold group estimates $M_v = \Pi(g_v)$ ($g_v \in G$) and $\hat{\Lambda}$ is faithful (Eq. S25), $\mathcal{E}(X) \geq 0$ and $F \geq 0$, with

$$\min_{\{g_v \in G\}} \mathcal{E}(X) = 0 \iff F = 0 \iff H = \{1_G\}, \tag{S44}$$

that is, if and only if the network $G$-torsor $\mathcal{P}_\eta$ admits a global section.

*Proof.* For (1), $\pi_\mu(\eta_e^{-1}) = \pi_\mu(\eta_e)^\top$ and $\operatorname{tr}(B) = \operatorname{tr}(B^\top)$ give

$$\operatorname{tr}\bigl[\pi_\mu(\eta_e)^\top M_u(\mu)^\top M_v(\mu)\bigr] = \operatorname{tr}\bigl[M_v(\mu)^\top M_u(\mu)\pi_\mu(\eta_e)\bigr] = \operatorname{tr}\bigl[\pi_\mu(\eta_e^{-1})^\top M_v(\mu)^\top M_u(\mu)\bigr], \tag{S45}$$

and under $M_v \mapsto \Pi(k)M_v$, $(M_u\Pi(\eta_e))^\top M_v$ is unchanged because $\Pi(k)^\top\Pi(k) = I$.

For (2), substituting Eq. S43 and using $\Pi(\xi_u^{-1}\eta_e\xi_v)^\top = \Pi(\xi_v)^\top\Pi(\eta_e)^\top\Pi(\xi_u)$ together with cyclic trace invariance yields

$$\operatorname{tr}\Bigl(W\Pi(\xi_v)^\top\Pi(\eta_e)^\top\bigl[\Pi(\xi_u)\Pi(\xi_u)^\top\bigr]M_u^\top M_v\Pi(\xi_v)\Bigr) = \operatorname{tr}\Bigl(W\Pi(\eta_e)^\top M_u^\top M_v\bigl[\Pi(\xi_v)\Pi(\xi_v)^\top\bigr]\Bigr) = \operatorname{tr}\bigl[W(M_u\Pi(\eta_e))^\top M_v\bigr], \tag{S46}$$

since $W$ commutes with every block-diagonal matrix $\Pi(\xi_v)$. Under $H \mapsto kHk^{-1}$, $\operatorname{tr}\pi_\mu(khk^{-1}) = \operatorname{tr}\pi_\mu(h)$ for each $h \in H$, leaving $f_\mu$ and $F$ unchanged.

For (3), every column of an orthogonal matrix $U \in O(n_\mu)$ has unit Euclidean norm, so each diagonal entry satisfies $U_{ii} \leq 1$, with $U_{ii} = 1$ if and only if the $i$-th column equals the $i$-th standard basis vector. Summing over $i = 1, \ldots, n_\mu$ gives

$$\operatorname{tr}(U) \leq n_\mu, \qquad \text{with } \operatorname{tr}(U) = n_\mu \iff U = I_{n_\mu}. \tag{S47}$$

When $M_v(\mu) = \pi_\mu(g_v)$, the trace on edge $e = (u, v, \eta_e)$ in Eq. S38 is $\operatorname{tr}\pi_\mu\bigl((g_u\eta_e)^{-1}g_v\bigr) \leq n_\mu$. Since $w_\mu > 0$, $\mathcal{E}(X) \geq 0$, and $\mathcal{E}(X) = 0$ holds if and only if $\pi_\mu\bigl((g_u\eta_e)^{-1}g_v\bigr) = I_{n_\mu}$ for all $\mu \in \hat{\Lambda}$ and $e \in E$. By faithfulness (Eq. S25), this reduces to $g_u\eta_e = g_v$ on every edge, which by Section S1.1 admits a solution $(g_v)_{v \in V}$ if and only if $H = \{1_G\}$.

Applying Eq. S47 to $U = \pi_\mu(h)$ for each $h \in H$ likewise gives $\operatorname{tr}\pi_\mu(h) \leq n_\mu$, so $f_\mu \leq n_\mu$ and $F \geq 0$. Since $w_\mu > 0$, $F = 0$ holds if and only if $\operatorname{tr}\pi_\mu(h) = n_\mu$, and hence $\pi_\mu(h) = I_{n_\mu}$, for all $\mu \in \hat{\Lambda}$ and $h \in H$ (and across $\overline{H}$ by continuity). By Eq. S25, this holds if and only if every $h \in H$ equals $1_G$, i.e., $H = \{1_G\}$. $\square$

To analyze the settling update in Eq. S42, let $\mathcal{E}_I(M)$ denote the unweighted consistency energy obtained by setting $W = I$ ($w_\mu = 1$) in Eq. S38:

$$\mathcal{E}_I(M) := \frac{1}{|E|} \sum_{e=(u,v,\eta_e)\in E} \operatorname{tr}\Bigl[I - \bigl(M_u\Pi(\eta_e)\bigr)^\top M_v\Bigr]. \tag{S48}$$

**Theorem S2 (Monotonic Energy Descent and Convergence).** Let $\{M^{(t)}\}_{t \geq 0}$ be generated by the settling update in Eq. S42 from any initial state satisfying $\|M_v^{(0)}\|_F^2 = D$ for all $v \in V$. Then $\mathcal{E}_I(M^{(t+1)}) \leq \mathcal{E}_I(M^{(t)})$ holds for every $t \geq 0$, and the sequence $\{\mathcal{E}_I(M^{(t)})\}$ converges to a finite non-negative limit as $t \to \infty$.

*Proof.* By Eq. S42, every sweep preserves the vertex norm $\|M_v^{(t)}\|_F^2 = D$ for all $v \in V$ and $t \geq 0$. For any state $M = (M_v)_{v \in V}$ with $\|M_v\|_F^2 = D$, orthogonality of $\Pi(\eta_e)$ implies $\|M_u\Pi(\eta_e)\|_F^2 = \|M_u\|_F^2 = D$. Since $\operatorname{tr}(I) = \sum_{\mu \in \hat{\Lambda}} n_\mu = D$, expanding the squared Frobenius norm on each edge $e = (u, v, \eta_e) \in E$ gives

$$\|M_u\Pi(\eta_e) - M_v\|_F^2 = \|M_u\Pi(\eta_e)\|_F^2 + \|M_v\|_F^2 - 2\operatorname{tr}\bigl[(M_u\Pi(\eta_e))^\top M_v\bigr] = 2\operatorname{tr}\Bigl[I - \bigl(M_u\Pi(\eta_e)\bigr)^\top M_v\Bigr]. \tag{S49}$$

Dividing by $2|E|$ and summing over $e \in E$ shows that $\mathcal{E}_I(M)$ is bounded below by 0:

$$\mathcal{E}_I(M) = \frac{1}{2|E|} \sum_{e=(u,v,\eta_e)\in E} \|M_u\Pi(\eta_e) - M_v\|_F^2 \geq 0. \tag{S50}$$

Next, define the auxiliary quadratic potential on the ambient matrix space:

$$\mathcal{Q}(M) := \frac{1}{2} \sum_{e=(u,v,\eta_e)\in E} \|M_u\Pi(\eta_e) + M_v\|_F^2. \tag{S51}$$

Because each summand composes the convex function $\frac{1}{2}\|\cdot\|_F^2$ with the linear map $M \mapsto M_u\Pi(\eta_e) + M_v$, $\mathcal{Q}(M)$ is differentiable and convex across $M$. Expanding each squared norm via $\|M_u\Pi(\eta_e)\|_F^2 = \|M_u\|_F^2$ and collecting vertex incidences yields

$$\mathcal{Q}(M) = \frac{1}{2} \sum_{v \in V} d_v\|M_v\|_F^2 + \sum_{e=(u,v,\eta_e)\in E} \operatorname{tr}\bigl[(M_u\Pi(\eta_e))^\top M_v\bigr]. \tag{S52}$$

When $\|M_v\|_F^2 = D$ for all $v \in V$, using $\sum_{v \in V} d_v = 2|E|$ and $\sum_{e \in E} \operatorname{tr}[(M_u\Pi(\eta_e))^\top M_v] = |E|D - |E|\mathcal{E}_I(M)$ gives

$$\mathcal{Q}(M) = 2|E|D - |E|\,\mathcal{E}_I(M). \tag{S53}$$

Differentiating Eq. S52 with respect to $M_v$—using $\frac{\partial}{\partial X}(\frac{1}{2}\|X\|_F^2) = X$, $\frac{\partial}{\partial X}\operatorname{tr}(B^\top X) = B$, and $\operatorname{tr}[(M_v\Pi(\eta))^\top M_w] = \operatorname{tr}[M_v^\top M_w\Pi(\eta)^\top]$ on outgoing edges (with self-loops contributing to both incoming and outgoing terms)—recovers the update field $S_v$ in Eq. S42:

$$\frac{\partial \mathcal{Q}(M)}{\partial M_v} = d_v M_v + \sum_{(u,v,\eta)\in E} M_u\Pi(\eta) + \sum_{(v,w,\eta)\in E} M_w\Pi(\eta)^\top = S_v. \tag{S54}$$

Now let $M^+ = M^{(t+1)}$ denote the state after one sweep from $M = M^{(t)}$. Applying the supporting-hyperplane inequality for convex $\mathcal{Q}$ together with Eq. S53 gives

$$|E|\big(\mathcal{E}_I(M) - \mathcal{E}_I(M^+)\big) = \mathcal{Q}(M^+) - \mathcal{Q}(M) \geq \sum_{v\in V} \operatorname{tr}\big[S_v^\top(M_v^+ - M_v)\big]. \tag{S55}$$

For each $v \in V$, if $d_v = 0$ or $\|S_v\|_F = 0$, then $M_v^+ = M_v$ and $\operatorname{tr}[S_v^\top(M_v^+ - M_v)] = 0$; if $\|S_v\|_F > 0$, substituting $S_v = (\|S_v\|_F/\sqrt{D})M_v^+$ and using $\|M_v^+\|_F^2 = \|M_v\|_F^2 = D$ yields

$$\operatorname{tr}\big[S_v^\top(M_v^+ - M_v)\big] = \frac{\|S_v\|_F}{\sqrt{D}}\Big(D - \operatorname{tr}\big[(M_v^+)^\top M_v\big]\Big) = \frac{\|S_v\|_F}{2\sqrt{D}}\,\|M_v^+ - M_v\|_F^2 \geq 0. \tag{S56}$$

Summing over $v \in V$ yields

$$|E|\big(\mathcal{E}_I(M) - \mathcal{E}_I(M^+)\big) \geq \sum_{v\in V} \frac{\|S_v\|_F}{2\sqrt{D}}\,\|M_v^+ - M_v\|_F^2 \geq 0, \tag{S57}$$

so $\mathcal{E}_I(M^{(t+1)}) \leq \mathcal{E}_I(M^{(t)})$ for all $t \geq 0$. Because $\{\mathcal{E}_I(M^{(t)})\}$ is monotonically non-increasing and bounded below by 0, it converges to a finite non-negative limit. $\square$

Replacing $\|\cdot\|_F$ and $D$ in Eq. S42 by the $W$-weighted norm $\|S_v\|_W = \sqrt{\operatorname{tr}(W S_v^\top S_v)}$ and $\operatorname{tr}(W)$ yields the identical descent proof directly for the weighted consistency energy $\mathcal{E}(X)$.

When $H = \{1_G\}$, all paths from the initial vertex $v_1$ to any vertex $v \in V$ accumulate the same group element $g_v \in G$, so the full-rank group code $M_v = \Pi(g_v)$ is an exact fixed point of Eq. S42 with $\mathcal{E}(X) = 0$. When $H \neq \{1_G\}$, distinct paths from $v_1$ to the same percept $v$ differ by closed-loop holonomies $h \in H$ and assign conflicting codes $\Pi(hg_v)$ belonging to the same right coset $Hg_v \in H\backslash G$. Averaging these predictions over $H$ cancels the conflicting directions while preserving the $H$-invariant subspace, yielding a collapsed steady-state code at each vertex that represents $H\backslash G$ and accounts for both the channel ranks $f_\mu$ and the loop mismatch $F$.

**Proposition S3 (Quotient Encoding and Rank Collapse).** Let $X = (V, E)$ be a connected sensorimotor multigraph ($|E| \geq 1$) with initial vertex $v_1 \in V$ and holonomy subgroup $H \leq G$ at $v_1$, and assume $\sum_{\mu\in\hat{\Lambda}} f_\mu > 0$. For each vertex $v \in V$, let $g_v \in G$ be the accumulated action along any path from $v_1$ to $v$, and define the subgroup-averaged vertex code

$$M_v^* := c\,\overline{\Pi}_H\Pi(g_v), \qquad \text{where } c := \sqrt{\frac{D}{\sum_{\mu\in\hat{\Lambda}} f_\mu}}. \tag{S58}$$

Then:

1. **Quotient encoding and dynamical fixed point:** $M_v^*$ depends only on the right coset $Hg_v \in H\backslash G$ and satisfies exact transport $M_u^*\Pi(\eta_e) = M_v^*$ across every edge $e = (u, v, \eta_e) \in E$, and is a fixed point of the settling update in Eq. S42 with $\|M_v^*\|_F^2 = D$.
2. **Rank collapse and residual loop mismatch $F$:** In each channel $\mu \in \hat{\Lambda}$, $M_v^*(\mu)$ has rank $f_\mu$. Removing the common norm-rescaling factor $c$ via $\overline{M}_v := c^{-1}M_v^* = \overline{\Pi}_H\Pi(g_v)$ yields residual consistency energy $\mathcal{E}(X)\big|_{\overline{M}} = F$.

*Proof.* Because $H$ is a subgroup, multiplication by any $h_0 \in H$ and inversion $h \mapsto h^{-1}$ permute $H$ bijectively, so the subgroup average $\overline{\Pi}_H$ in Eq. S39 (taking the closure $\overline{H} = \overline{\langle h_\gamma\rangle}$ and replacing $\frac{1}{|H|}\sum_{h\in H}$ by the normalized Haar integral $\int_{\overline{H}}(\cdot)\,dh$ when $H$ is infinite) satisfies

$$\overline{\Pi}_H\Pi(h_0) = \overline{\Pi}_H, \qquad \overline{\Pi}_H^\top = \overline{\Pi}_H = \overline{\Pi}_H^2 \qquad (\forall h_0 \in H). \tag{S59}$$

For (1), if $g_v'$ is the accumulated action along any other path from $v_1$ to $v$, traversing the second path forward and the first path in reverse forms a closed loop at $v_1$, so $g_v' = h_0 g_v$ for some $h_0 \in H$. By Eq. S59, $\overline{\Pi}_H\Pi(g_v') = \overline{\Pi}_H\Pi(h_0)\Pi(g_v) = \overline{\Pi}_H\Pi(g_v)$, showing that $M_v^*$ depends solely on the coset $Hg_v \in H\backslash G$. Similarly, for any edge $e = (u, v, \eta_e) \in E$, $g_u\eta_e$ is also a path action from $v_1$ to $v$, so $g_u\eta_e = h_e g_v$ with $h_e \in H$, giving $M_u^*\Pi(\eta_e) = c\,\overline{\Pi}_H\Pi(h_e g_v) = M_v^*$. Moreover, Eq. S59 and $\Pi(g_v)\Pi(g_v)^\top = I$ give

$$\|\overline{\Pi}_H\Pi(g_v)\|_F^2 = \operatorname{tr}\big[\Pi(g_v)^\top\overline{\Pi}_H^\top\overline{\Pi}_H\Pi(g_v)\big] = \operatorname{tr}(\overline{\Pi}_H) = \sum_{\mu\in\hat{\Lambda}} f_\mu, \tag{S60}$$

whence $\|M_v^*\|_F^2 = c^2\sum_{\mu\in\hat{\Lambda}} f_\mu = D$. Substituting $M^*$ into Eq. S42, every incoming edge contributes $M_u^*\Pi(\eta_e) = M_v^*$ and every outgoing edge contributes $M_w^*\Pi(\eta_e)^\top = M_v^*\Pi(\eta_e)\Pi(\eta_e)^\top = M_v^*$, so $S_v = d_v M_v^* + d_v M_v^* = 2d_v M_v^*$ ($d_v \geq 1$ by connectedness) and $\sqrt{D}\,S_v/\|S_v\|_F = M_v^*$.

For (2), restricting Eq. S59 to channel $\mu$ shows that $\overline{\pi}_{\mu,H}^{\top} = \overline{\pi}_{\mu,H} = \overline{\pi}_{\mu,H}^{2}$ is an orthogonal projector, whose eigenvalues are 1 (with multiplicity $f_\mu = \operatorname{tr} \overline{\pi}_{\mu,H}$) and 0 (with multiplicity $n_\mu - f_\mu$). Right-multiplying by $\pi_\mu(g_v) \in O(n_\mu)$ and scaling by $c > 0$ preserves matrix rank and scales the unit singular values to $c$, giving $\operatorname{rank}(M_v^*(\mu)) = f_\mu$. Finally, on the unscaled projection code $\overline{M}_v = \overline{\Pi}_H \Pi(g_v)$, exact transport $\overline{M}_u(\mu)\pi_\mu(\eta_e) = \overline{M}_v(\mu)$ implies

$$\operatorname{tr}\left[\pi_\mu(\eta_e)^\top \overline{M}_u(\mu)^\top \overline{M}_v(\mu)\right] = \|\overline{M}_v(\mu)\|_F^2 = \operatorname{tr}(\overline{\pi}_{\mu,H}) = f_\mu \tag{S61}$$

on every edge $e \in E$; substituting this into Eq. S38 gives $\mathcal{E}(X)\big|_{\overline{M}} = \sum_{\mu \in \hat{\Lambda}} w_\mu (n_\mu - f_\mu) = F$. $\square$

## S2. Experimental Details and Controls

**S2.1 Sensory Inputs.** In both Test 1 and Test 2, the agent receives raw sensory observations without spatial coordinates, object labels, or feature parsing; each observation is treated as an undivided whole percept and compared solely to detect perceptual recurrence (Fig. S1):

- **Test 1 (visual–tactile composite percept):** At each step, the sensory input combines a $32 \times 32$ RGB visual frame ($32 \times 32 \times 3$) with a $6 \times 4$ tactile matrix into a single multimodal percept, illustrated in Fig. S1(a) for a representative bare-hand observation (left) and stick-holding condition (right).
- **Test 2 (four-mount visual percept):** At each step, the sensory input is a single $48 \times 192$ RGB image ($48 \times 192 \times 3$) formed by horizontally concatenating four $48 \times 48$ sub-views across the four mounts (from left to right: cup, tetrahedron, vase, and sphere), as shown in Fig. S1(b).

**S2.2 World-Model Baseline Selection and Adaptation.** The official TD-MPC2 and V-JEPA 2-AC (referred to as V-JEPA 2 in the main text) implementations were first evaluated under the same sensory stream and displacement inputs. Both performed poorly on multi-step cross-modal trials, reaching only 0.28 and 0.27 on Return at the end of P0 (Table S1). Diagnostics traced this gap to two interface mismatches rather than model capacity (scaling the official V-JEPA 2-AC predictor across 11.4M, 38.9M, and 304.4M parameters yielded held-out losses of 0.549, 0.548, and 0.582): (i) sensory encoding (upscaling the $6 \times 4$ tactile array into image channels in official TD-MPC2, or pairing frozen natural-video ViT-L features with fixed random tactile projections in official V-JEPA 2-AC), and (ii) continuous Gaussian action sampling snapped post hoc to discrete moves.

To ensure comparisons against strong baselines, both world models were adapted directly to discrete multimodal transitions while preserving their core learning and planning mechanisms and keeping the data rule identical (raw percepts and own-movement displacements only, with goal attainment defined by the same frozen percept threshold):

- **End-to-end percept encoder:** Both adapted models share a lightweight encoder trained from scratch that maps the visual input via a 3-layer convolutional stack and the tactile array via a 2-layer MLP into equal-dimensional embeddings concatenated into a joint percept representation (vision-only in Test 2).
- **Core world-model objectives:** Adapted TD-MPC2 retains SimNorm latent dynamics, symlog reward and ensemble $Q$-value prediction, hindsight goal relabeling, and policy-prior-guided Model Predictive Path Integral control (MPPI); adapted V-JEPA 2-AC retains reward-free self-supervised prediction via a block-causal Transformer over interleaved percept and displacement tokens trained against an exponential-moving-average target encoder.
- **Native discrete sequence planning:** At test time, both planners sample and refit categorical distributions directly over allowed discrete move sequences rather than snapping continuous proposals.

These adaptations substantially improved both baselines across all phases (Table S1) and serve as the world-model baselines reported in the main text.

**S2.3 Shortest-Path Success.** Table S2 reports Test 1 success rates at the end of each phase under the strict shortest-path budget of $d$ moves (zero extra moves allowed). Action-anchored coding achieves 0.94–0.98 across all phases and tasks within exactly $d$ moves, closely matching its $d + 2$ performance in Table S1.

**S2.4 Computational Cost.** Table S3 summarizes total wall-clock learning hours across all three seeds and six phases ($6 \times 10^5$ stream steps per seed), GPU usage during learning, and mean decision time per move in Test 1. Whereas the adapted world-model baselines require 12.68–15.91 h of GPU gradient training, action-anchored coding completes online graph construction and algebraic settling in 0.51 h total (using the GPU during learning solely for batch nearest-neighbor matching of raw sensory arrays, while evaluating candidate move sequences on the CPU at test time).

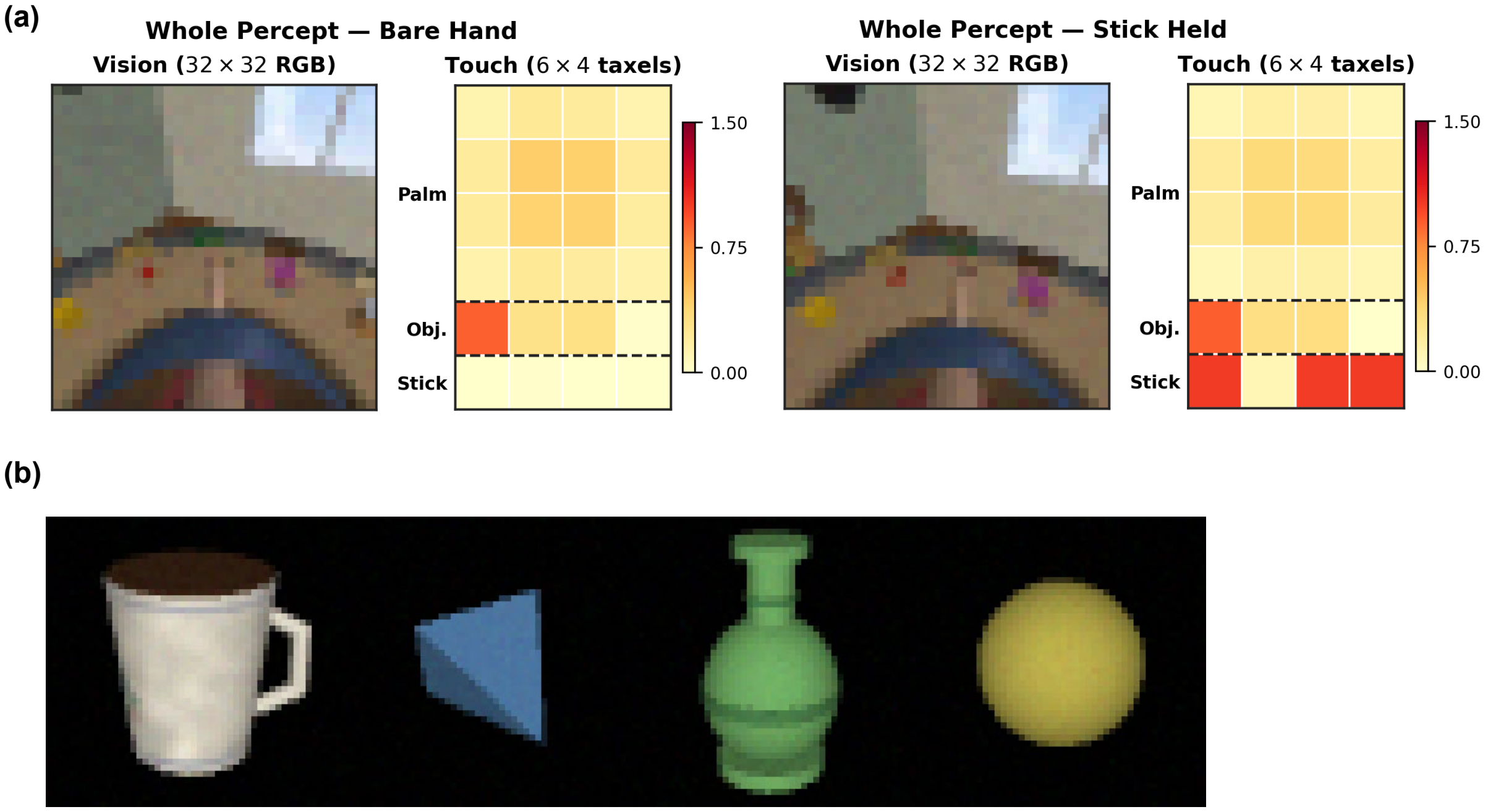


**Fig. S1.** Raw sensory inputs treated as undivided whole percepts. (a) Test 1 multimodal percepts combining a $32 \times 32$ RGB visual view and a $6 \times 4$ tactile array: an example percept in the bare-hand condition (left) and the stick-holding condition (right). (b) Test 2 visual percept: a $48 \times 192$ RGB image formed by concatenating four $48 \times 48$ views of the four mounted objects (from left to right: cup, tetrahedron, vase, and sphere).

**Table S1. Comparison of action-anchored coding against official and adapted world-model baselines at the end of each phase in Test 1 (success within $d + 2$ moves, mean $\pm$ 95% CI across $3$ seeds).**

| Method | Task | P0 | P1 | P2 | P3 | P4 | P5 |
| --- | --- | --- | --- | --- | --- | --- | --- |
| Action-anchored | T1 | 0.99 ± 0.03 | 0.98 ± 0.01 | 0.98 ± 0.04 | 0.98 ± 0.03 | 0.98 ± 0.02 | 0.99 ± 0.00 |
| Action-anchored | T2 | 0.99 ± 0.02 | 0.96 ± 0.07 | 0.97 ± 0.06 | 0.97 ± 0.04 | 0.97 ± 0.01 | 0.95 ± 0.04 |
| Action-anchored | Return | 0.98 ± 0.02 | 0.96 ± 0.01 | 0.97 ± 0.05 | 0.95 ± 0.00 | 0.97 ± 0.01 | 0.97 ± 0.02 |
| TD-MPC2 (adapted) | T1 | 0.97 ± 0.07 | 0.98 ± 0.05 | 0.99 ± 0.01 | 0.97 ± 0.00 | 1.00 ± 0.01 | 0.96 ± 0.08 |
| TD-MPC2 (adapted) | T2 | 0.85 ± 0.14 | 0.88 ± 0.08 | 0.90 ± 0.09 | 0.93 ± 0.05 | 0.94 ± 0.01 | 0.92 ± 0.04 |
| TD-MPC2 (adapted) | Return | 0.58 ± 0.12 | 0.69 ± 0.12 | 0.75 ± 0.12 | 0.72 ± 0.13 | 0.77 ± 0.09 | 0.75 ± 0.05 |
| V-JEPA 2-AC (adapted) | T1 | 0.98 ± 0.07 | 0.98 ± 0.02 | 1.00 ± 0.01 | 0.97 ± 0.08 | 0.98 ± 0.08 | 0.97 ± 0.09 |
| V-JEPA 2-AC (adapted) | T2 | 0.96 ± 0.01 | 0.96 ± 0.08 | 0.94 ± 0.04 | 0.96 ± 0.05 | 0.95 ± 0.00 | 0.92 ± 0.06 |
| V-JEPA 2-AC (adapted) | Return | 0.80 ± 0.22 | 0.84 ± 0.09 | 0.85 ± 0.08 | 0.77 ± 0.25 | 0.83 ± 0.10 | 0.85 ± 0.08 |
| TD-MPC2 (official) | T1 | 0.70 ± 0.03 | 0.72 ± 0.14 | 0.78 ± 0.18 | 0.71 ± 0.36 | 0.86 ± 0.25 | 0.82 ± 0.20 |
| TD-MPC2 (official) | T2 | 0.62 ± 0.23 | 0.49 ± 0.34 | 0.53 ± 0.20 | 0.69 ± 0.17 | 0.71 ± 0.06 | 0.70 ± 0.07 |
| TD-MPC2 (official) | Return | 0.28 ± 0.27 | 0.24 ± 0.30 | 0.22 ± 0.14 | 0.37 ± 0.04 | 0.41 ± 0.05 | 0.42 ± 0.14 |
| V-JEPA 2-AC (official) | T1 | 0.83 ± 0.04 | 0.81 ± 0.21 | 0.82 ± 0.17 | 0.58 ± 0.54 | 0.78 ± 0.26 | 0.67 ± 0.52 |
| V-JEPA 2-AC (official) | T2 | 0.55 ± 0.30 | 0.48 ± 0.15 | 0.52 ± 0.29 | 0.50 ± 0.40 | 0.48 ± 0.17 | 0.55 ± 0.11 |
| V-JEPA 2-AC (official) | Return | 0.27 ± 0.16 | 0.26 ± 0.14 | 0.26 ± 0.01 | 0.25 ± 0.07 | 0.23 ± 0.18 | 0.28 ± 0.04 |

**Table S2. Strict shortest-path success (within exactly $d$ moves) at the end of each phase in Test 1 (mean $\pm$ 95% CI across $3$ seeds).**

| Method | Task | P0 | P1 | P2 | P3 | P4 | P5 |
|---|---|---|---|---|---|---|---|
| Action-anchored | T1 | 0.98 ± 0.05 | 0.97 ± 0.05 | 0.96 ± 0.05 | 0.97 ± 0.04 | 0.98 ± 0.04 | 0.97 ± 0.02 |
| Action-anchored | T2 | 0.98 ± 0.04 | 0.96 ± 0.07 | 0.97 ± 0.07 | 0.97 ± 0.04 | 0.97 ± 0.00 | 0.94 ± 0.03 |
| Action-anchored | Return | 0.97 ± 0.04 | 0.95 ± 0.02 | 0.96 ± 0.03 | 0.94 ± 0.01 | 0.97 ± 0.02 | 0.96 ± 0.01 |
| TD-MPC2 (adapted) | T1 | 0.97 ± 0.07 | 0.98 ± 0.05 | 0.99 ± 0.01 | 0.95 ± 0.04 | 1.00 ± 0.01 | 0.95 ± 0.08 |
| TD-MPC2 (adapted) | T2 | 0.84 ± 0.14 | 0.88 ± 0.09 | 0.88 ± 0.10 | 0.92 ± 0.03 | 0.93 ± 0.01 | 0.91 ± 0.04 |
| TD-MPC2 (adapted) | Return | 0.57 ± 0.12 | 0.69 ± 0.12 | 0.73 ± 0.09 | 0.70 ± 0.14 | 0.75 ± 0.10 | 0.75 ± 0.04 |
| V-JEPA 2-AC (adapted) | T1 | 0.98 ± 0.07 | 0.97 ± 0.04 | 0.99 ± 0.01 | 0.91 ± 0.20 | 0.97 ± 0.07 | 0.92 ± 0.13 |
| V-JEPA 2-AC (adapted) | T2 | 0.77 ± 0.11 | 0.74 ± 0.09 | 0.72 ± 0.09 | 0.73 ± 0.07 | 0.71 ± 0.05 | 0.65 ± 0.04 |
| V-JEPA 2-AC (adapted) | Return | 0.61 ± 0.08 | 0.64 ± 0.10 | 0.59 ± 0.07 | 0.58 ± 0.27 | 0.57 ± 0.14 | 0.70 ± 0.09 |
| Chance | T1 | 0.44 ± 0.23 | 0.40 ± 0.12 | 0.45 ± 0.09 | 0.22 ± 0.09 | 0.45 ± 0.09 | 0.28 ± 0.15 |
| Chance | T2 | 0.16 ± 0.08 | 0.16 ± 0.11 | 0.13 ± 0.01 | 0.11 ± 0.08 | 0.12 ± 0.05 | 0.14 ± 0.04 |
| Chance | Return | 0.03 ± 0.01 | 0.03 ± 0.04 | 0.03 ± 0.03 | 0.03 ± 0.03 | 0.04 ± 0.03 | 0.02 ± 0.01 |

**Table S3. Computational cost in Test 1: wall-clock learning hours summed across all $3$ seeds and phases P0–P5, GPU usage during learning, and mean decision time per move ($\pm$ 95% CI across $3$ seeds).**

| Method | Learning (h, all seeds) | GPU used in learning | Decision time (ms) |
|:---|---:|:---:|:---:|
| Action-anchored | 0.51 | yes | 64.1 $\pm$ 1.1 |
| TD-MPC2 (adapted) | 12.68 | yes | 44.9 $\pm$ 1.6 |
| V-JEPA 2-AC (adapted) | 15.91 | yes | 87.6 $\pm$ 9.8 |
| Chance | 0.00 | no | 0.2 $\pm$ 0.0 |



\end{document}